# Visual Dependence and Answer-Order Bias in Vision-Language Models for Echocardiographic Question Answering

Zahra Khaliq, MS[1], Jiancheng Ye, PhD[2,3]

[1] University of the Punjab, Gujranwala, Pakistan
[2] Weill Cornell Medicine, Cornell University, New York, NY, USA
[3] Feinberg School of Medicine, Northwestern University, Chicago, IL, USA

**Corresponding author:**
Jiancheng Ye, PhD
Weill Cornell Medicine, Cornell University, New York, NY, USA
jiancheng.ye@u.northwestern.edu

# Abstract

**Background:** Vision-language models are evaluated on echocardiogram question-answering benchmarks, but accuracy alone does not establish whether the models use the images. We investigated whether echocardiogram frames improve accuracy over text alone on MIMICEchoQA and how answer-option order affects the results.

**Methods:** We evaluated Qwen2.5-VL-7B (Qwen) and LLaVA-OneVision-7B (LLaVA) on 622 question-video pairs from 582 patients under four conditions: text only, one frame, eight frames, and eight frames from a different patient (Qwen only). Every question was run in up to 24 answer-option orders (58,016 outputs). Accuracy was averaged across orders, with patient-resampled 95% CIs. A color Doppler positive control and a blank-frame control (eight gray frames, with log-probability scoring) were added.

**Results:** Averaged across orders, eight frames were less accurate than text only: −8.1 percentage points for Qwen (95% CI −11.1 to −5.2) and −9.1 for LLaVA (−11.4 to −6.8). A single shared answer-option order could reverse the apparent effect of the images: for LLaVA on four-option questions, eight frames minus text only was −11.3 percentage points in the original order and +5.9 in the reversed order, whereas independent random orders for each question gave −3.6 (central 95% range −7.5 to 0.0). The color Doppler positive control reached 98.0% to 99.5% with eight frames. Using another patient’s frames changed Qwen accuracy by +1.0 (95% CI −0.6 to +2.6). Eight gray frames changed Qwen accuracy little (+0.9, 95% CI −0.7 to +2.4) and raised LLaVA accuracy (+4.8, +2.9 to +6.7), whereas eight echocardiogram frames were less accurate than gray frames (−9.0 and −14.4).

**Conclusion:** In these models, echocardiogram frames gave no overall accuracy benefit over text alone, and a single shared answer-option order could mislead. Echocardiogram question-answering benchmarks should report a text-only baseline, average over answer-option orders, and include different-patient, blank-frame and positive controls.

# Introduction

Vision-language models (VLMs) have been evaluated on clinical questions paired with medical images, including questions about echocardiogram videos.[1,2] Echocardiography is a widely used, video-based test, and echo-specific models such as EchoPrime, trained on millions of videos, and Echo-Vision-FM show how quickly this field is moving.[3–7] Echocardiography captures the motion of the heart over the cardiac cycle, which is essential for diagnosing some conditions, such as valvular disease.[8] If a model can truly read the video, it could support reporting and decision-making by clinicians. Before any such use, however, we need benchmarks that show whether a model is actually using the video.

Benchmarks usually report only accuracy, but a model can score well without using the video, for example by guessing from the question text alone.[9,10] In medical tests that combine images and text, accuracy on multiple-choice questions can hide flawed reasoning,[1] and models have been reported to rely mainly on the text, so that adding images helps little when the text is already informative.[11] A text-only baseline is therefore needed to show how much the video adds. This matters in medical benchmarks in particular, because the wording of a question can carry hints about the answer.[12,13] In multiple-choice questions, models can also be biased by the position or letter of an option, such as always choosing A. Large language models are known to be sensitive to the order of answer options.[14,15] Giving a model frames from a different patient is a simple test of whether it uses the patient’s own images.

MIMICEchoQA is a benchmark for question answering on echocardiogram videos.[2,16] It contains 622 multiple-choice questions paired with echocardiogram videos from 582 patients, with two, three, or four answer options. Many questions use ordered clinical scales, such as mild, moderate, and severe. Such scales may raise the risk of shortcuts, because the text of the answer and its position can be linked. The benchmark’s question–answer pairs were reviewed by two board-certified cardiologists.[16] The open question is therefore whether eight sparsely sampled still frames contain the evidence needed to answer them.

We tested whether providing echocardiogram frames improves accuracy over text alone on MIMICEchoQA. We used two open vision-language models, Qwen2.5-VL-7B (Qwen) and LLaVA-OneVision-7B (LLaVA). The conditions were text only, one frame, and eight frames, plus, as controls, eight frames from a different patient (Qwen only) and eight blank gray frames. Every question was run in all of its answer-option orders, up to 24 for four-option questions (the blank gray frames were run in a log-probability analysis with rotated option orders). We also ran a positive control, a view-recognition task on clips without color, and a manual review of 70 cases.

# Methods

**Dataset.** We used MIMICEchoQA,[2,16] which comprises 622 questions paired with echocardiogram videos from 582 patients; the videos come from MIMIC-IV-Echo.[17] The PhysioNet documentation states that every question is from a different patient, but we found 38 patients with more than one question, so we clustered inference by patient (Supplementary Note 3). The numbers of questions with two, three and four options and their chance levels are given in Table 1. The data were obtained through credentialed access to PhysioNet.[18]

**Models and conditions.** The main experiments used two open-weight vision-language models: Qwen2.5-VL-7B[19], which we ran under conditions A to D, and LLaVA-OneVision-7B[20], which we ran under conditions A to C. The four conditions were: A, text only; B, one frame from the middle of the clip (the fifth of eight); C, eight evenly spaced frames from the first seven-eighths of the clip; and D, eight frames from a different patient (Qwen only), which served as a control. The prompt was the same for all conditions. It listed only the options that exist for each question and asked for a single letter. We used greedy decoding. Implementation details are in Supplementary Note 1. In every image condition the models received separate still images, not a video. The eight frames were at positions $\text{round}(j/8 \times (n - 1))$ for $j = 0$ to 7, so the final eighth of the clip is not sampled.

**Different-patient control.** Condition D tested whether the model uses the patient’s own frames or is influenced merely by the presence of echocardiogram frames. For each question, we selected one donor clip from a different patient, matched on view where possible and otherwise on view group and imaging mode (617 exact view matches and 5 view-group matches; 414 distinct donors). We used one fixed donor assignment (seed 20261012), so the confidence interval for the comparison of C with D is conditional on that assignment.

**Answer-option orders.** In multiple-choice questions, a model can be biased by the position of an option or by its letter, for example by always choosing “A”.[14] For the 320 four-option questions we used all 24 orders. For the single three-option question we used all 6 orders, and for each two-option question we used 2 orders, the original and the reversed. We averaged each question’s accuracy over all of its orders, giving an order-averaged question-level accuracy.

**Manual review.** As a descriptive quality check, one reviewer (Z.K.) examined the eight frames of 70 cases for Qwen, selected by outcome group rather than at random from all questions: five groups defined by Qwen’s answers (20 correct with text only but wrong with eight frames, 20 the reverse, 10 wrong in both with a changed answer, 10 correct in both, and 10 correct with eight frames but different with frames from another patient), with cases drawn at random within each group. For each case the reviewer first rated four items blind to the reference answer and the model outputs, then saw the reference answer and rated its consistency with the video.

**Positive control.** To check that the pipeline passes on a recognizable visual feature, we asked “Is color Doppler visible in the echocardiogram?” (options Yes and No, in both orders) under conditions A, B and C, using the same frame extraction, prompt template, model code and parser. We sampled 100 clips with and 100 without color Doppler (seed 20261129), labeled only when the view metadata and the color content of the pixels agreed (Supplementary Note 2).

**Answer-content analyses.** To check whether the position and text of the correct answer explain the order effects, we tabulated the correct answers by question type and original position, and compared the accuracy of each condition with a majority-answer baseline built from the reference answers of other patients (excluding the patient’s own questions) for questions with the same wording and options. For ordinal items (options all severity words with distinct ranks), we compared accuracy in the ascending and descending severity order with the mean over all orders (Supplementary Tables 1 to 3). We also split the recurring questions by whether the majority answer matched the reference answer (Supplementary Table 4), and replaced each question’s frames with those of other patients given the identical prompt (Supplementary Table 5).

**Blank-frame control and log-probability analysis.** To separate the effect of image input from that of the echocardiogram, we included condition E, eight uniform gray frames (RGB 128, 128, 128) at the size of the clip’s frames. We repeated conditions A, C and E in these two models and in two additional open-weight models, Qwen3-VL-8B[21] and MedGemma-4B[22], with one forward pass per prompt, reading the log-probabilities of the option letters, in cyclic rotations of the options (2, 3 or 4, so that each option appeared once at each position; 1,885 prompts per condition). Accuracy was averaged over rotations. A de-biased answer was the option with the highest log-probability after normalizing over the available letters and averaging across rotations. For yes/no items we computed the area under the receiver operating characteristic curve (AUROC) of $\log P(\text{yes}) - \log P(\text{no})$.

**View-recognition task.** To test whether the models could tell views apart from frames, we asked “Which echocardiographic view is shown?” (apical four-chamber or parasternal long-axis, in both orders) with text only, one frame and eight frames, in 152 clips without color (76 per view, one per patient and view; labels from the view metadata), scored by letter log-probabilities (Supplementary Note 3).

**Statistical analysis.** The primary measure was order-averaged question-level accuracy, with each question as one data point. We compared C with A for each model, B with A and C with B where reported, and, for Qwen, D with C. We calculated 95% confidence intervals with a patient-clustered percentile bootstrap (582 patients, 10,000 resamples, seed 20261102), because 38 patients contributed more than one question; the same bootstrap was used for D versus A. p values came from a patient-level sign-flip test (20,000 flips; Monte Carlo $p = (k + 1)/(R + 1)$) with Holm correction within four families (primary, secondary, condition B and exploratory). We also drew 10,000 random assignments of the 24 orders to the four-option questions to simulate independent shuffling. The overall chance level is 37.1%, the average of the chance levels of the three question types weighted by their numbers of questions; the 320 four-option questions are also reported separately (Supplementary Tables 6 and 7).

**Analysis structure.** The primary comparison was eight frames versus text only (C vs A) in each model. The different-patient condition (D) was an exploratory control. The analyses of answer-option order, blank-frame control, log-probability analysis, view-recognition task, positive control, answer content, yes/no items, independent shuffling, higher-resolution check and manual review are exploratory. Changes of answers between conditions are in Supplementary Table 8.

**Code and reproducibility.** All scripts are publicly available in a GitHub repository (github.com/zahrakhaliq/MIMICEchoQA).

# Results

The study included 622 questions from 582 patients (Table 1). Each question was run in all possible answer-option orders (2, 6 or 24), giving 58,016 outputs, all parsed successfully (Figure 1, Table 1, Supplementary Table 9).

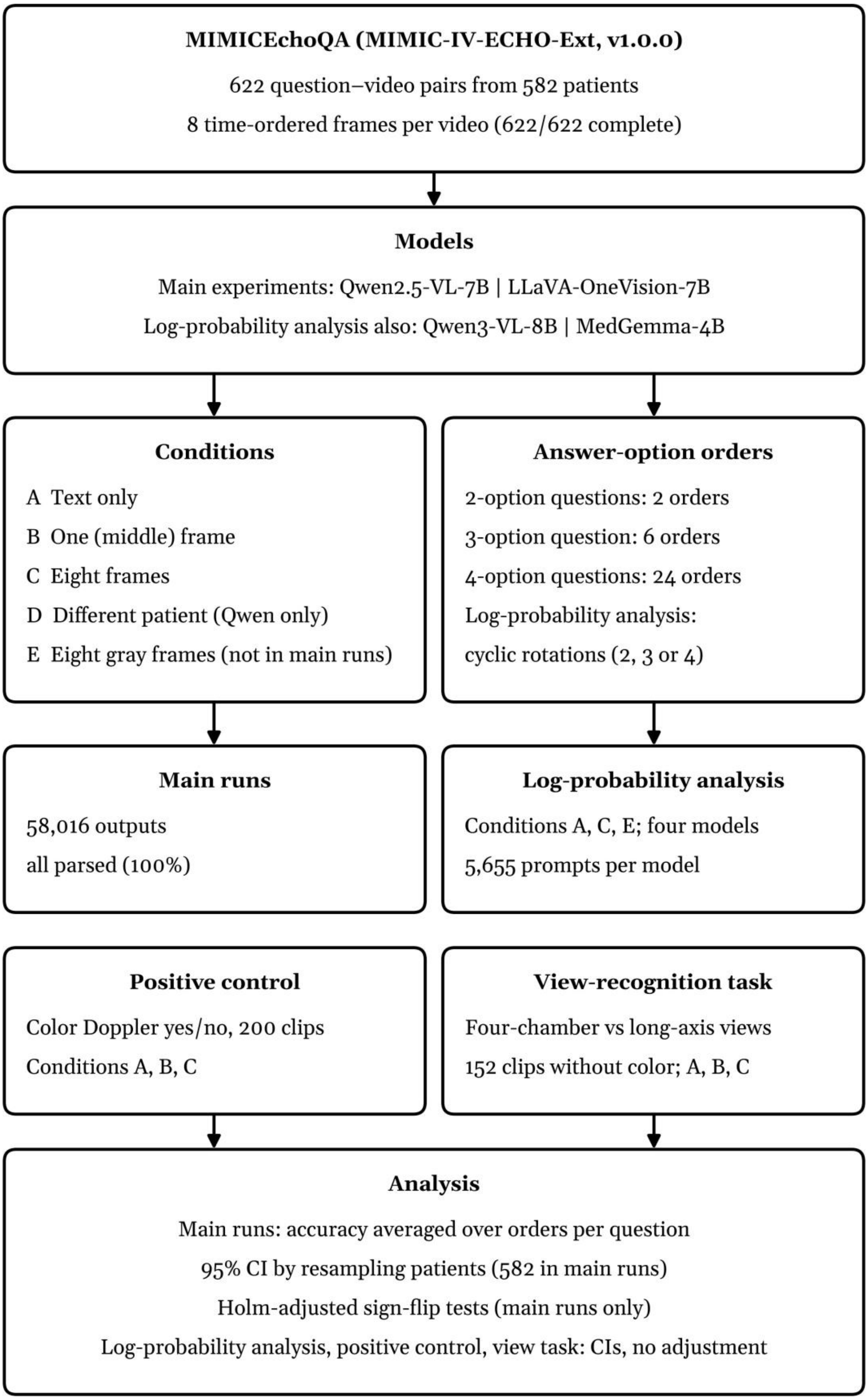

**Figure 1.** Study flowchart, from the MIMICEchoQA dataset to the final analysis

**Table 1.** Characteristics of the study sample by question type

| Characteristic | All | Two-option | Three-option | Four-option |
| --- | --- | --- | --- | --- |
| Questions (records) | 622 | 301 | 1 | 320 |
| Patients | 582 | 290 | 1 | 309 |
| Chance (uniform random) | 37.1% | 50.0% | 33.3% | 25.0% |
| Reference answer A / B / C / D | 154 / 357 / 90 / 21 | 146 / 155 / – / – | 0 / 1 / 0 / – | 8 / 201 / 90 / 21 |
| Original-order majority-letter baseline (always ‘B’) | 57.4% | 51.5% | 100% (1 / 1) | 62.8% |

Patient counts by question type sum to 600, not 582, because 18 patients contributed questions of more than one type.

Qwen accuracy was 50.6% with text only and 42.5% with eight frames, and LLaVA accuracy was 51.9% and 42.8%, respectively (Table 2).

**Table 2.** Order-averaged accuracy by model, condition and question type.

| Model | Condition | All questions (n=622) | 2-option (n=301) | 4-option only (n=320) |
| --- | --- | --- | --- | --- |
| Qwen | A | 50.6 (47.5–53.8) | 72.3 (67.8–76.6) | 30.3 (27.2–33.4) |
| Qwen | B | 36.7 (33.5–39.9) | 49.8 (44.2–55.4) | 24.3 (21.5–27.3) |
| Qwen | C | 42.5 (39.2–45.8) | 61.3 (55.9–66.4) | 25.0 (22.0–28.1) |
| Qwen | D | 43.5 (40.2–46.7) | 62.8 (57.5–67.9) | 25.5 (22.5–28.5) |
| LLaVA | A | 51.9 (49.1–54.7) | 77.6 (73.7–81.3) | 27.8 (26.0–29.6) |
| LLaVA | B | 42.3 (39.4–45.2) | 61.5 (56.9–66.1) | 24.4 (22.1–26.9) |
| LLaVA | C | 42.8 (39.8–45.9) | 62.8 (58.1–67.4) | 24.2 (21.7–26.8) |
| Chance level | | 37.1% | 50.0% | 25.0% |

Values are order-averaged accuracy (%) with 95% CIs from resampling patients. A = text only; B = one frame; C = eight frames; D = eight frames from a different patient (Qwen only). Qwen = Qwen2.5-VL-7B; LLaVA = LLaVA-OneVision-7B.

Averaged across answer-option orders, accuracy with eight frames was lower than with text only for both models. For Qwen, the difference was −8.1 percentage points (95% CI −11.1 to −5.2), and for LLaVA, −9.1 percentage points (95% CI −11.4 to −6.8); the adjusted p value was 0.0001 for both models (Table 3). Adding the patient’s own frames changed 35.9% of Qwen and 22.5% of LLaVA responses (Supplementary Table 8).

**Table 3.** Paired differences in order-averaged accuracy between conditions

| Model | Contrast | Stratum | n | Difference, pp (95% CI) | p (sign-flip) | p (Holm) |
| --- | --- | --- | --- | --- | --- | --- |
| Qwen | C vs A | all | 622 | −8.1 (−11.1 to −5.2) | <0.0001 | 0.0001 |
| Qwen | C vs A | 2-option | 301 | −11.0 (−16.2 to −5.8) | <0.0001 | 0.0003 |
| Qwen | C vs A | 4-option only | 320 | −5.3 (−8.3 to −2.2) | 0.0009 | 0.0028 |
| LLaVA | C vs A | all | 622 | −9.1 (−11.4 to −6.8) | <0.0001 | 0.0001 |
| LLaVA | C vs A | 2-option | 301 | −14.8 (−18.9 to −10.8) | <0.0001 | 0.0003 |
| LLaVA | C vs A | 4-option only | 320 | −3.6 (−5.7 to −1.5) | 0.0007 | 0.0028 |
| Qwen | B vs A | all | 622 | −14.0 (−16.9 to −11.0) | <0.0001 | 0.0008 |
| Qwen | B vs A | 2-option | 301 | −22.4 (−27.7 to −17.2) | <0.0001 | 0.0008 |
| Qwen | B vs A | 4-option only | 320 | −5.9 (−8.7 to −3.2) | <0.0001 | 0.0008 |
| LLaVA | B vs A | all | 622 | −9.6 (−12.0 to −7.3) | <0.0001 | 0.0008 |
| LLaVA | B vs A | 2-option | 301 | −16.1 (−20.4 to −12.0) | <0.0001 | 0.0008 |
| LLaVA | B vs A | 4-option only | 320 | −3.4 (−5.3 to −1.4) | 0.0005 | 0.0035 |
| Qwen | C vs B | all | 622 | +5.9 (+3.5 to +8.3) | <0.0001 | 0.0008 |
| Qwen | C vs B | 2-option | 301 | +11.5 (+6.9 to +16.0) | <0.0001 | 0.0008 |
| Qwen | C vs B | 4-option only | 320 | +0.7 (−1.1 to +2.4) | 0.4742 | 1.0000 |
| LLaVA | C vs B | all | 622 | +0.5 (−0.6 to +1.6) | 0.3788 | 1.0000 |
| LLaVA | C vs B | 2-option | 301 | +1.3 (−0.8 to +3.4) | 0.2803 | 1.0000 |
| LLaVA | C vs B | 4-option only | 320 | −0.2 (−1.1 to +0.6) | 0.5936 | 1.0000 |
| Qwen | D vs C | all | 622 | +1.0 (−0.6 to +2.6) | 0.2547 | 1.0000 |
| Qwen | D vs C | 2-option | 301 | +1.5 (−1.5 to +4.5) | 0.3869 | 1.0000 |
| Qwen | D vs C | 4-option only | 320 | +0.5 (−0.9 to +1.9) | 0.5205 | 1.0000 |
| Qwen | D vs A | all | 622 | −7.1 (−10.1 to −4.2) | – | – |

Difference = first-named condition minus second-named condition (C vs A: eight frames minus text only); negative values indicate lower accuracy with the first-named condition. pp = percentage points. p values are from a patient-level sign-flip test; Holm-adjusted within each family (primary: C vs A, all questions; secondary: C vs A by question type; condition B: B vs A and C vs B; exploratory: D vs C). All conditions were compared on identical answer-option orders and identical questions. Differences are computed from unrounded values. The strata were defined by the number of options (two; three or four; four only). The three- or four-option stratum ($n = 321$) is not shown because it adds only the single three-option question to the 320 four-option questions, but it belongs to the Holm families: the secondary family had 6 tests, the condition B family 16 and the exploratory family 4. Monte Carlo p values are $(k + 1)/(R + 1)$ with $R = 20{,}000$ sign flips, so the smallest attainable value is 0.00005; raw p values shown as <0.0001 are at or near this simulation floor ($k = 0$ gives 0.00005; $k = 1$ gives about 0.0001). D vs A is descriptive and was not tested.

In secondary analyses by question type, eight frames were again less accurate than text only. For the 301 two-option questions the difference was −11.0 percentage points for Qwen (95% CI −16.2 to −5.8) and −14.8 for LLaVA (−18.9 to −10.8; adjusted p 0.0003 for both), and for the 320 four-option questions −5.3 (−8.3 to −2.2) and −3.6 (−5.7 to −1.5; adjusted p 0.0028 for both). With eight frames, four-option accuracy was close to the 25% chance level (25.0% for Qwen and 24.2% for LLaVA), while two-option accuracy remained above 50% (61.3% and 62.8%; Table 2, Table 3, Figure 2).

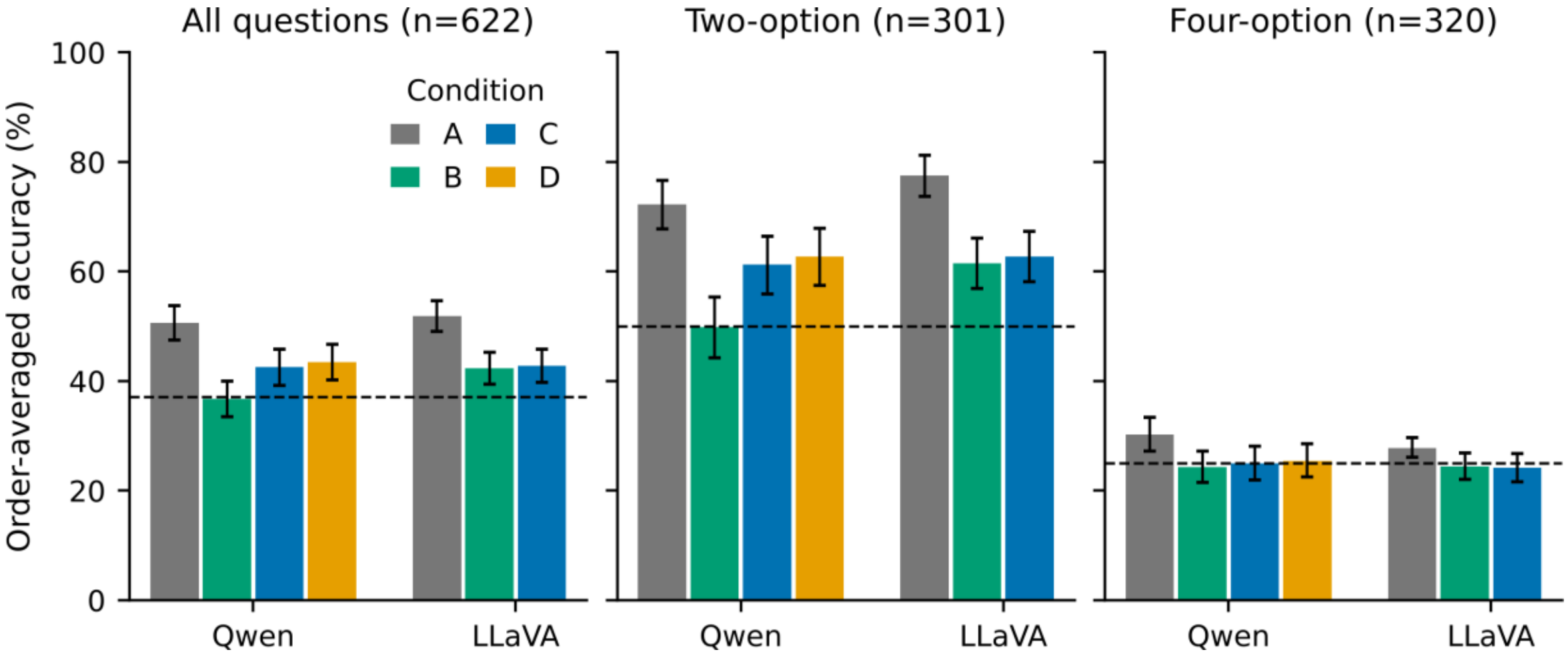

**Figure 2.** Order-averaged accuracy by model, condition and question type.

A = text only; B = one frame; C = eight frames; D = eight frames from a different patient (Qwen only).

Qwen = Qwen2.5-VL-7B; LLaVA = LLaVA-OneVision-7B. Error bars show 95% CIs from resampling patients. Dashed lines show the chance level.

The paired differences between conditions are shown in Figure 3.

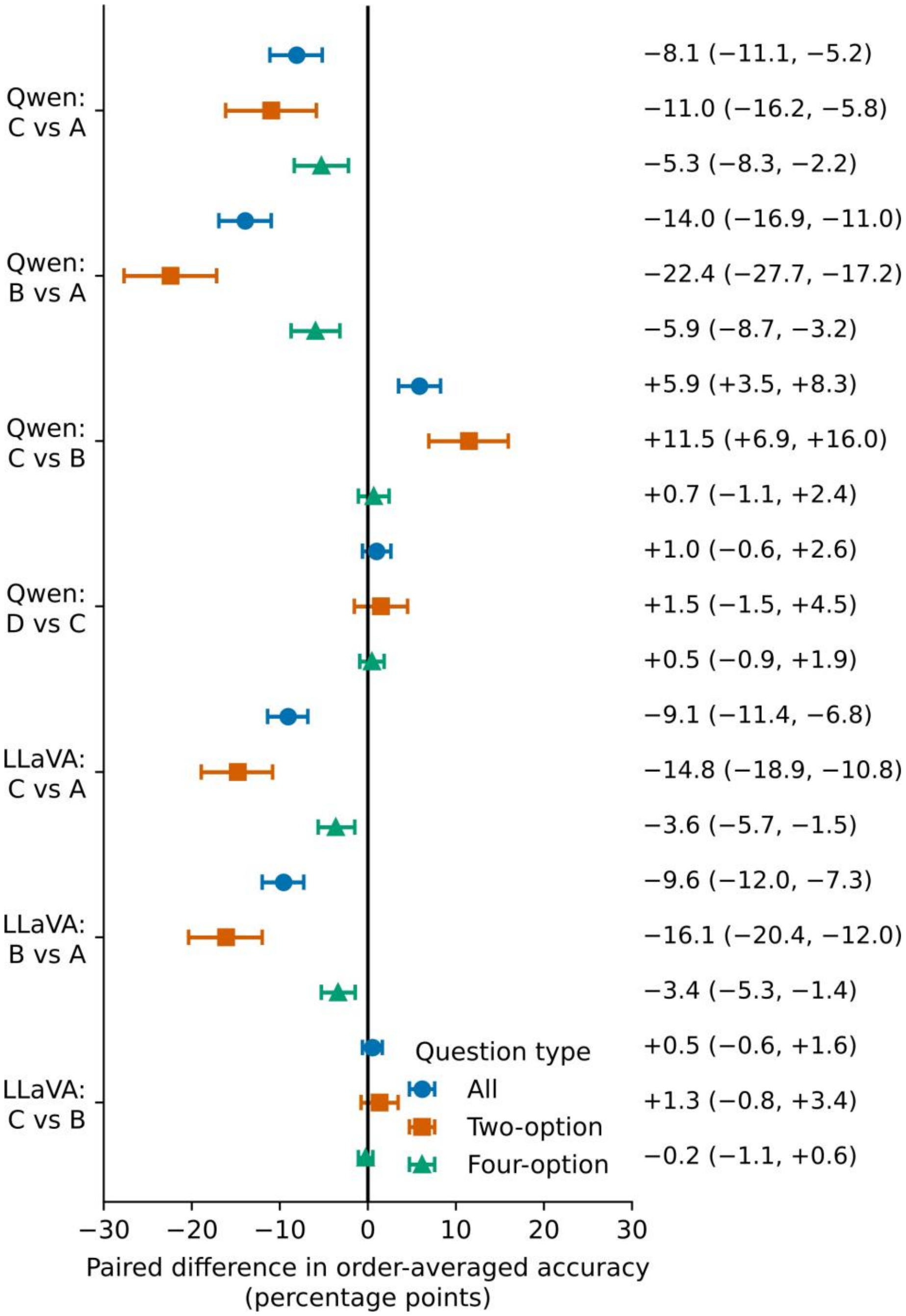

**Figure 3.** Paired differences in order-averaged accuracy between conditions, by model and question type.

Points show the difference in percentage points (C minus A, B minus A, C minus B, and D minus C for Qwen); horizontal bars show 95% CIs from resampling patients; the vertical line marks zero. A = text only; B = one frame; C = eight frames; D = eight frames from a different patient.

Accuracy depended strongly on the answer-option order. For the 320 four-option questions, text-only accuracy ranged from 17.2% to 52.5% for Qwen and from 7.2% to 55.0% for LLaVA across the 24 orders (Figure 4, Supplementary Table 6).

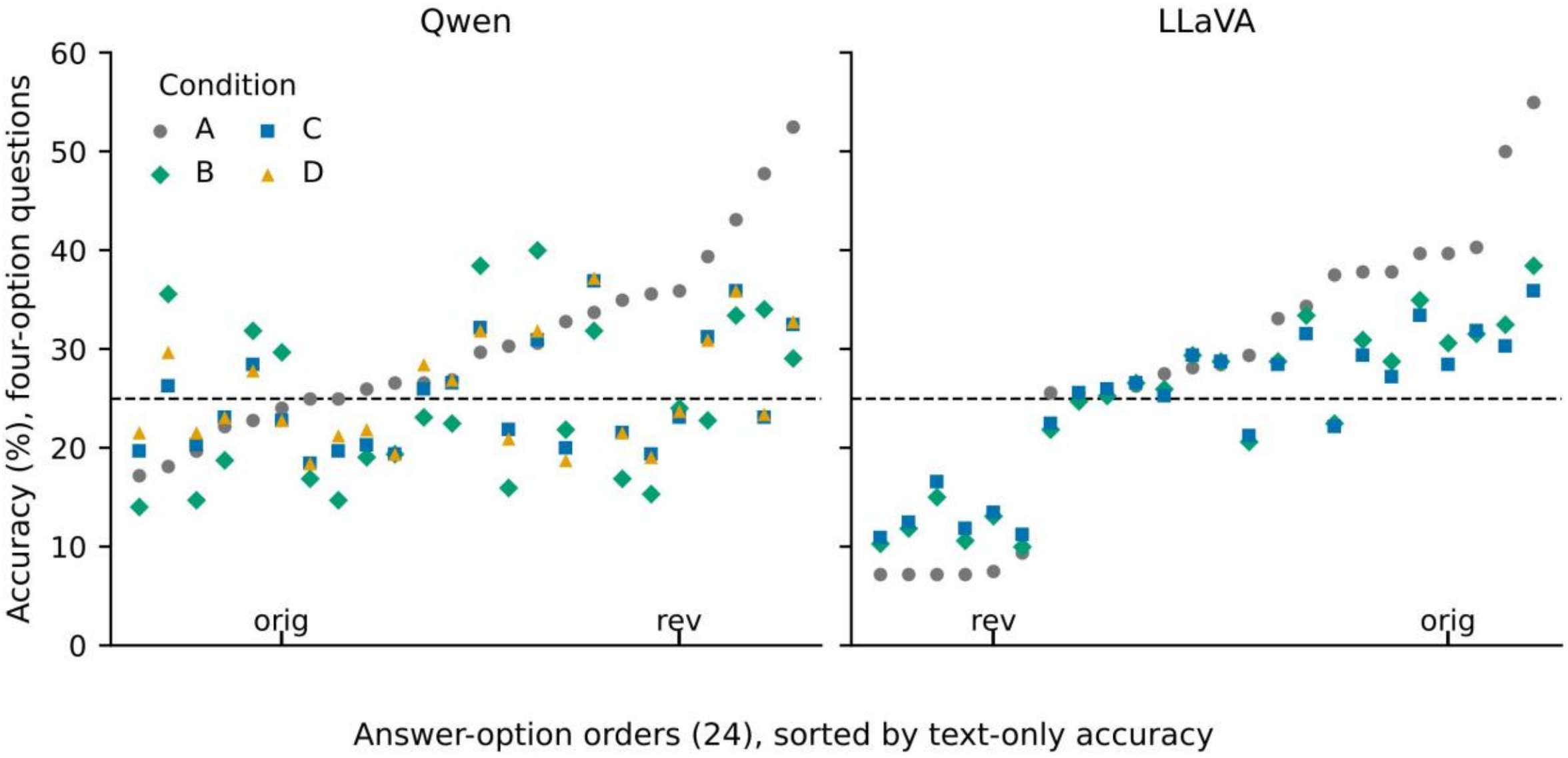

**Figure 4.** Accuracy across the 24 answer-option orders, by model and condition, for four-option questions. Each point is one answer-option order. Orders are sorted by text-only accuracy within each model panel; ‘orig’ and ‘rev’ mark the original and reversed orders. A = text only; B = one frame; C = eight frames; D = eight frames from a different patient (Qwen only). Qwen = Qwen2.5-VL-7B; LLaVA = LLaVA-OneVision-7B. Dashed line = 25% chance level. Each point applies one permutation, the same for every four-option question; the ranges therefore describe 24 shared orderings, not independent per-question shuffling.

LLaVA’s text-only accuracy was 39.7% in the original order and 7.5% in the reversed order, and it predicted letter A in 63.5% of its text-only answers (Table 4, Supplementary Table 10 and Supplementary Figure 1; two-option results are in Supplementary Table 11).

**Table 4.** Accuracy in the original and reversed answer-option orders, by model, condition and question type.

| Model | Question type | Condition | Original | Reversed | Mean of original and reversed |
| --- | --- | --- | --- | --- | --- |
| Qwen | all | A | 51.4 (47.6–55.4) | 49.7 (45.7–53.7) | 50.6 (47.3–53.8) |
| Qwen | all | B | 39.9 (36.2–43.7) | 36.3 (32.6–40.0) | 38.1 (34.7–41.6) |
| Qwen | all | C | 42.1 (38.2–46.0) | 41.0 (37.1–44.9) | 41.6 (38.0–45.0) |
| Qwen | all | D | 42.9 (39.1–46.7) | 42.0 (37.9–45.9) | 42.4 (38.9–45.9) |
| Qwen | 2-option | A | 80.4 (75.8–84.9) | 64.1 (58.5–69.5) | 72.3 (67.8–76.6) |
| Qwen | 2-option | B | 50.5 (44.8–56.2) | 49.2 (43.5–54.7) | 49.8 (44.2–55.4) |
| Qwen | 2-option | C | 62.5 (56.9–67.9) | 60.1 (54.5–65.5) | 61.3 (55.9–66.4) |
| Qwen | 2-option | D | 64.1 (58.6–69.4) | 61.5 (55.8–66.9) | 62.8 (57.5–67.9) |
| Qwen | 4-option only | A | 24.1 (19.4–28.9) | 35.9 (30.7–41.3) | 30.0 (26.4–33.7) |
| Qwen | 4-option only | B | 29.7 (24.8–34.7) | 24.1 (19.5–28.8) | 26.9 (23.1–30.7) |
| Qwen | 4-option only | C | 22.8 (18.4–27.5) | 23.1 (18.7–27.8) | 23.0 (19.3–26.7) |
| Qwen | 4-option only | D | 22.8 (18.3–27.5) | 23.8 (19.1–28.5) | 23.3 (19.7–27.0) |
| LLaVA | all | A | 58.7 (54.7–62.6) | 40.7 (36.8–44.5) | 49.7 (46.5–52.9) |
| LLaVA | all | B | 47.6 (43.7–51.5) | 34.4 (30.7–38.2) | 41.0 (37.8–44.2) |
| LLaVA | all | C | 46.3 (42.4–50.2) | 36.0 (32.2–39.8) | 41.2 (37.9–44.4) |
| LLaVA | 2-option | A | 79.1 (74.4–83.6) | 76.1 (71.0–81.0) | 77.6 (73.7–81.3) |
| LLaVA | 2-option | B | 65.8 (60.4–71.1) | 57.1 (51.5–62.7) | 61.5 (56.9–66.1) |
| LLaVA | 2-option | C | 65.4 (60.2–70.7) | 60.1 (54.7–65.6) | 62.8 (58.1–67.4) |
| LLaVA | 4-option only | A | 39.7 (34.3–45.2) | 7.5 (4.8–10.4) | 23.6 (20.6–26.6) |
| LLaVA | 4-option only | B | 30.6 (25.7–35.8) | 13.1 (9.6–16.8) | 21.9 (18.7–25.2) |
| LLaVA | 4-option only | C | 28.4 (23.7–33.3) | 13.4 (9.9–17.2) | 20.9 (17.8–24.2) |

Values are accuracy (%) with 95% CIs from resampling patients. A = text only; B = one frame; C = eight frames; D = eight frames from a different patient (Qwen only). Qwen = Qwen2.5-VL-7B; LLaVA = LLaVA-OneVision-7B. Only the original and reversed orders are shown. Mean of original and reversed differs from the 24-order average in Table 2.

Tables 4 and 5 show only the original and reversed orders. For LLaVA, the difference between eight frames and text only was −11.3 percentage points in the original order, +5.9 in the reversed order (Table 5) and −3.6 averaged over all 24 orders. Across the 24 orders, the difference ranged from −24.7 to +8.1 points for Qwen (positive in 8 orders) and from −19.7 to +9.4 for LLaVA (positive in 10; Supplementary Figure 2), so a single shared order can mislead, although the original and reversed orders were not the extremes. Across all 622 questions, the differences between eight frames and text only in the original order were −9.3 percentage points for Qwen and −12.4 for LLaVA, consistent in direction with the order-averaged differences of −8.1 and −9.1, respectively (Table 5). Among the 320 four-option questions, independently randomizing the answer-option order for each question reduced the variation in accuracy differences. Across 10,000 simulations, the differences were −5.3 percentage points for Qwen (central 95% range −10.0 to −0.6) and −3.6 for LLaVA (−7.5 to 0.0).

**Table 5.** Differences in accuracy between conditions in the original and reversed answer-option orders, by model and question type

| Model | Contrast | Question type | Original | Reversed | Mean of original and reversed |
|---|---|---|---|---|---|
| Qwen | C vs A | all | −9.3 (−12.6 to −5.9) | −8.7 (−12.9 to −4.5) | −9.0 (−12.1 to −5.9) |
| Qwen | C vs A | 2-option | −17.9 (−23.5 to −12.3) | −4.0 (−10.1 to +2.1) | −11.0 (−16.2 to −5.8) |
| Qwen | C vs A | 4-option only | −1.3 (−4.9 to +2.5) | −12.8 (−18.3 to −7.5) | −7.0 (−10.5 to −3.6) |
| Qwen | C vs B | all | +2.3 (−1.0 to +5.5) | +4.7 (+1.6 to +7.8) | +3.5 (+0.7 to +6.1) |
| Qwen | C vs B | 2-option | +12.0 (+6.6 to +17.2) | +11.0 (+6.4 to +15.5) | +11.5 (+6.9 to +16.0) |
| Qwen | C vs B | 4-option only | −6.9 (−10.6 to −3.2) | −0.9 (−4.9 to +3.0) | −3.9 (−6.7 to −1.2) |
| Qwen | D vs C | all | +0.8 (−1.3 to +3.0) | +1.0 (−1.6 to +3.6) | +0.9 (−1.0 to +2.8) |
| Qwen | D vs C | 2-option | +1.7 (−2.0 to +5.3) | +1.3 (−2.0 to +4.6) | +1.5 (−1.5 to +4.5) |
| Qwen | D vs C | 4-option only | +0.0 (−2.5 to +2.5) | +0.6 (−3.3 to +4.6) | +0.3 (−2.1 to +2.8) |
| LLaVA | C vs A | all | −12.4 (−16.2 to −8.7) | −4.7 (−7.9 to −1.6) | −8.5 (−11.2 to −5.9) |
| LLaVA | C vs A | 2-option | −13.6 (−18.2 to −9.3) | −15.9 (−21.7 to −10.4) | −14.8 (−18.9 to −10.8) |
| LLaVA | C vs A | 4-option only | −11.3 (−17.2 to −5.4) | +5.9 (+3.5 to +8.7) | −2.7 (−6.0 to +0.8) |
| LLaVA | C vs B | all | −1.3 (−3.7 to +1.1) | +1.6 (+0.3 to +3.0) | +0.2 (−1.2 to +1.6) |
| LLaVA | C vs B | 2-option | −0.3 (−3.5 to +2.8) | +3.0 (+0.6 to +5.6) | +1.3 (−0.8 to +3.4) |
| LLaVA | C vs B | 4-option only | −2.2 (−5.9 to +1.5) | +0.3 (−0.7 to +1.5) | −0.9 (−2.9 to +0.9) |

Values are differences in percentage points (95% CI from resampling patients). Difference = first-named condition minus second-named condition (C vs A: eight frames minus text only). A = text only; B = one frame; C = eight frames; D = eight frames from a different patient (Qwen only). Qwen = Qwen2.5-VL-7B; LLaVA = LLaVA-OneVision-7B. These are descriptive comparisons without multiplicity adjustment. The mean of original and reversed differs from the 24-order average in Table 3.

The 256 ordinal items are a clinically interpretable subset of the same order effect: in all of them the original order was the ascending severity order. Text-only accuracy changed strongly with the direction of the order, in opposite directions for the two models: Qwen scored 19.9% in ascending and 38.7% in descending severity order, and LLaVA 46.9% and 9.8%, compared with 32.3% and 28.3% as the mean over all orders (Supplementary Table 3).

Reference answers were also predictable from other patients’ labels for the same question and options. For the 290 questions whose wording and options recurred in at least five other patients, a majority-answer baseline built from the reference answers of other patients was correct for 82.4% (95% CI 78.0 to 86.8; Supplementary Table 2). On the same 290 questions, text-only accuracy was 62.2% for Qwen and 58.4% for LLaVA, and eight-frame accuracy 47.4% and 44.1%. Where the majority answer matched the reference answer (238 questions), eight frames lowered accuracy by 18.8 percentage points in both models (95% CI −23.8 to −14.1 for Qwen and −22.7 to −15.1 for LLaVA); where it differed (46 questions), the change was +3.6 (−4.9 to +13.3) and +7.8 (+3.9 to +12.2; Supplementary Table 4).

In the original order, the position of the correct answer was fixed for the severity terms and for yes/no answers (Supplementary Table 1). Among the 320 four-option questions the correct answer was B in 201 (62.8%), C in 90, D in 21 and A in 8. An always-B rule would therefore be correct for 62.8% in the original order but only 28.1% in the reversed order, whereas an always-A rule would be correct for 2.5% and 6.6%; LLaVA’s text-only accuracy fell from 39.7% to 7.5%, so an always-A rule cannot explain the reversal, although a more general position preference may contribute.

For the 296 yes/no items, eight frames lowered both sensitivity and specificity in both models (Supplementary Table 12), so the change was not a simple shift towards yes or no; balanced accuracy, the mean of the two, fell from 72.1% to 61.2% for Qwen and from 77.6% to 62.5% for LLaVA.

In the exploratory different-patient control for Qwen, accuracy was 43.5% with the other patient’s frames and 42.5% with the patient’s own frames, a difference of +1.0 percentage points (95% CI −0.6 to +2.6) that was not significant (Table 2, Table 3, Figure 3). Swapping the frames changed 10.8% of answers (95% CI 9.3 to 12.4; Supplementary Table 8). Using every other patient with the identical prompt as donor (not matched on view), the difference was +0.2 points for Qwen (95% CI −2.1 to +2.5) and +0.2 for LLaVA (−2.1 to +2.4; Supplementary Table 5).

To test whether the loss came from image input or from the echocardiogram itself, we scored conditions A, C and E by log-probability in four models (Supplementary Tables 13 to 15). Order-averaged accuracy over the cyclic rotations was 49.8% with text only, 41.7% with eight frames and 50.7% with eight gray frames for Qwen, and 52.0%, 42.3% and 56.8% for LLaVA. Eight echocardiogram frames were less accurate than eight gray frames (−9.0 and −14.4 points, Supplementary Table 14), whereas gray frames were not less accurate than text only overall (+0.9 and +4.8), although Qwen was 2.4 points lower on four-option questions (−4.0 to −0.8; Supplementary Table 14). De-biased accuracy gave the same pattern. For the 296 yes/no items the AUROC was 0.81, 0.66 and 0.83 with text only, eight frames and gray frames for Qwen, and 0.88, 0.71 and 0.90 for LLaVA. Results differed in the two additional models. In Qwen3-VL-8B, text-only accuracy was 34.0% (95% CI 30.7 to 37.3), close to the 37.1% chance level (47.8% on two-option and 21.1% on four-option questions).

Eight frames raised accuracy relative to text only (+3.1 points, 95% CI −0.3 to +6.7; +11.5 on two-option questions, +4.9 to +18.1) but lowered it on four-option questions (−4.7, −7.0 to −2.4), and eight frames were less accurate than gray frames (−8.6, −12.0 to −5.3). In MedGemma-4B, order-averaged accuracy was 50.0% with eight frames and 51.1% with text only (−1.0, −4.0 to +1.9), and eight frames were not less accurate than gray frames (+0.9, −2.3 to +4.1). De-biased accuracy was lower with eight frames than with text only (−8.2, −12.8 to −3.7) but higher than with gray frames (+7.1, +2.5 to +11.6). The option letters held 0.66 of MedGemma’s probability. The yes/no AUROC fell with eight frames in both models (0.67 to 0.61; 0.82 to 0.73; Supplementary Tables 14 and 15).

In the view-recognition task (152 clips), Qwen’s accuracy was at chance in every condition (50.0%, 95% CI 42.2 to 57.9) because it always chose “apical four-chamber”, but its AUROC was above chance with one frame (0.60, 95% CI 0.51 to 0.69) and 0.58 (0.49 to 0.67) with eight. LLaVA accuracy was 50.0% with text only, 51.0% with one frame and 45.7% with eight frames (eight frames minus text only −4.3, 95% CI −9.6 to +1.0); its AUROC with eight frames was 0.38 (0.29 to 0.47), significantly below chance (Supplementary Table 16). The same was seen in each answer order separately (AUROC 0.38 in both).

In secondary analyses, one frame was less accurate than text only for both models (−14.0 points for Qwen; −9.6 for LLaVA), and eight frames were more accurate than one frame overall only for Qwen (+5.9, 95% CI +3.5 to +8.3), because of the two-option questions (Table 3).

In the positive control (100 clips with and 100 without color Doppler), text-only accuracy was exactly 50.0% for both models, because both answered “Yes” to every text-only prompt, with 100 clips per class. With one frame, accuracy was 99.0% (97.5 to 100.0) for Qwen and 97.3% (95.5 to 98.8) for LLaVA, and with eight frames 99.5% (98.5 to 100.0) and 98.0% (96.3 to 99.3; Supplementary Table 17). The models therefore detected a conspicuous color signal, which does not show that they can use finer findings.

The finding was clearly visible in 39 cases, maybe or partly unclear in 28 and not visible in 3; coverage was complete in 40 and frame quality good or OK in 41. The reference answer was consistent with the video in 50 cases and could not be confirmed in 20 (Table 6, Supplementary Tables 18 and 19). Because the cases were selected by outcome group and are not representative, we report no confidence intervals or tests.

**Table 6.** Manual review ratings (70 cases)

| Rating | Level | n | % |
| --- | --- | --- | --- |
| Finding visible | Yes | 39 | 55.7 |
| | Maybe or partly unclear | 28 | 40.0 |
| | No | 3 | 4.3 |
| Coverage of the eight frames | Yes | 40 | 57.1 |
| | Partial | 26 | 37.1 |
| | No | 4 | 5.7 |
| Clip matches question | Yes | 67 | 95.7 |
| | No | 3 | 4.3 |
| Reference consistent with clip | Yes | 50 | 71.4 |
| | Doubt | 20 | 28.6 |
| Frame quality | Good | 22 | 31.4 |
| | OK | 19 | 27.1 |
| | Fair | 20 | 28.6 |
| | Poor | 9 | 12.9 |

Manual review of 70 cases (eight frames each). The first four ratings (finding visible, frame quality, coverage and question–clip match) were entered blind to the reference answer, and the fifth (reference consistency) was entered after the reference answer was revealed. The cases were selected by outcome group, not at random from all questions. “Maybe or partly unclear” pools Maybe (22), partly unclear (5) and Yes/Maybe (1). Frame quality pools combined labels with the nearest level (Good/OK 1 into OK; Fair/Poor 1 into Fair; Poor/OK 2 into Poor). “Doubt” means the reference answer could not be confirmed from the frames. Raw counts are in Supplementary Table 19.

# Discussion

## Main findings

Averaged across answer-option orders, adding eight frames lowered accuracy compared with text only. Qwen fell from 50.6% to 42.5% and LLaVA from 51.9% to 42.8%. This agrees with a report that adding images did not improve, and sometimes reduced, accuracy when the accompanying text was highly informative.[11] The original report gave 34.0% for Qwen2.5-VL-7B-Instruct, using native video input and direct string matching;[2] this differs from our still-image, multiple-choice setup, so the figures are not directly comparable (our accuracy was 42.1% with eight frames and 51.4% with text only in the original order).

In Qwen and LLaVA, the blank-frame control shows that the loss was not caused by image input alone: eight gray frames did not reproduce the loss, whereas eight echocardiogram frames did. This is consistent with the frames moving answers away from the majority answer, which matched the reference answer for most recurring questions (Supplementary Table 4); it does not show whether the models misread the frames. In LLaVA and Qwen3-VL-8B, gray frames raised accuracy, so image input can itself shift the answer prior. In the two additional models the results were mixed: eight frames were less accurate than gray frames in Qwen3-VL-8B, but not in MedGemma-4B in order-averaged accuracy, so the loss with eight frames was not replicated consistently in these models. In the view-recognition task, Qwen separated the two views only weakly (AUROC 0.60 with one frame) and LLaVA’s AUROC was below chance with eight frames, so the models did not reliably recognize the views; this is consistent with, but does not explain, the lack of benefit from frames.

The majority-answer baseline built from other patients was 82.4%, whereas text-only accuracy was 62.2% for Qwen and 58.4% for LLaVA. In the original order, the position of the correct answer followed its text for the severity terms and yes/no answers, and in the four-option questions the correct answer was B in 62.8%. Language priors and shortcuts have also been reported in other medical visual question answering benchmarks, such as VQA-RAD and SLAKE.[12,23,24]

## Option orders

Text-only accuracy on the four-option questions varied widely across the 24 answer-option orders, from 17.2% to 52.5% for Qwen and from 7.2% to 55.0% for LLaVA. For LLaVA on four-option questions, the difference between eight frames and text only changed sign between the original and the reversed order, so one shared order can reverse the apparent effect of the images for these questions, although not over all questions together (Table 5). Accuracy from a single order is therefore not reliable,[14,15] so we report the average over all orders.

## Different-patient control and manual review

In the different-patient control for Qwen, replacing the patient’s own frames with frames from a different patient changed accuracy by only +1.0 percentage points (95% CI −0.6 to +2.6). It does not show that the model ignores the frames, because the control was matched only on view and imaging mode, swapping the frames changed 10.8% of the answers, and a view-matched donor may show the same finding. Multimodal models have been reported to make systematic visual errors and to score below chance on specialized medical questions under simple probing.[25,26] In the manual review, the finding was clearly visible in only 39 of 70 cases, so some questions may not be answerable from eight frames. These 70 cases were not representative: the effect of the frames was +0.3 percentage points for Qwen and −7.0 for LLaVA, compared with −8.1 and −9.1 overall.

## Recommendations for future benchmarks

Future echocardiogram question-answering benchmarks should report a text-only baseline next to the video result. They should shuffle the answer options, or use all orders, and report the average. They should also include a different-patient control, a blank-frame control and a positive control, in line with the emphasis on transparent, task-specific reporting in the TRIPOD-LLM guideline.[27]

## Limitations

This study has several limitations. First, the main experiments used two 7-billion-parameter models, and two additional models (Qwen3-VL-8B and MedGemma-4B) were tested only in the log-probability analysis, where Qwen3-VL-8B’s text-only accuracy was at chance, so the results apply only to these models and settings. Second, we used one prompt template with greedy letter decoding, eight separate still frames, and one resolution setting (the higher-resolution check in Supplementary Note 1 covered only the original and reversed orders); the log-probability analysis used cyclic rotations, not all 24 orders, and MedGemma-4B’s option letters held only part of the probability. Third, the different-patient control was matched only on view and imaging mode, and we used one fixed donor assignment, so its confidence interval does not include variation from drawing other donors. Fourth, LLaVA-OneVision-7B handled one image and several images differently, and we did not give the models native video input.

# Conclusion

In the tested models and settings, echocardiogram frames gave no overall accuracy benefit over text alone. Averaged across answer-option orders, eight frames were less accurate than text only for both main models, and a single shared answer-option order could reverse the apparent effect of the frames: for LLaVA on four-option questions the difference changed sign between the original and the reversed order. In these two models blank gray frames did not reproduce the loss, although image input alone can shift answers. Reference answers were also largely predictable from other patients’ labels for the same question and options. Before any claim of clinical capability, benchmarks should report a text-only baseline, average over answer-option orders, and include different-patient, blank-frame and positive controls.

# Declarations

## Ethics approval and consent to participate

This study used the MIMIC-IV-ECHO-Ext-MIMICEchoQA dataset, which contains de-identified data and is available on PhysioNet through credentialed access under a data use agreement. The creation of the MIMIC-IV source databases was approved by the Institutional Review Board of Beth Israel Deaconess Medical Center, which waived the requirement for informed consent. This secondary analysis involved no contact with participants and no access to identifiable information, so separate ethics approval and informed consent were not required.

## Consent for publication

Not applicable.

## Availability of data and materials

The dataset is available through credentialed access on PhysioNet (https://physionet.org/content/mimic-iv-ext-echoqa/1.0.0/. The code is available at: https://github.com/zahrakhaliq/MIMICEchoQA.

## Competing interests

None.

## Funding

None.

## Authors’ contributions

JY conceived and designed the study. ZK and JY analyzed the data, interpreted the results, and wrote the manuscript. All authors approved the final version of the manuscript.

## Acknowledgements

None.

# Supplementary material

## Supplementary Note 1. Implementation details

**Qwen2.5-VL-7B.** We used Qwen2.5-VL-7B-Instruct (cc594898137f460bfe9f0759e9844b3ce807cfb5) in float16. Image size was capped at max_pixels = 256 × 28 × 28 (200,704), with min_pixels = 50,176.

**LLaVA-OneVision-7B.** We used llava-hf/llava-onevision-qwen2-7b-ov-hf (revision 0d50680527681998e456c7b78950205bedd8a068) in float16, with the library’s default preprocessing. For multi-image input, each image was given one tile.

**Qwen3-VL-8B.** We used Qwen/Qwen3-VL-8B-Instruct (revision 0c351dd01ed87e9c1b53cbc748cba10e6187ff3b) in float16. Image size was capped at max_pixels = 256 × 32 × 32 (262,144). Its text-only accuracy (34.0%) was close to the 37.1% chance level (95% CI 30.7 to 37.3).

**MedGemma-4B.** We used google/medgemma-4b-it (revision 290cda5eeccbee130f987c4ad74a59ae6f196408) with the language model in bfloat16 and the vision encoder in float16, encoding the eight images one at a time to fit in GPU memory, with the processor’s default image preprocessing. The two additional models were run on the same hardware type (2 × Tesla T4); library versions are recorded in each run’s configuration file.

**Hardware and software.** We ran the models in a private cloud environment on 2 × Tesla T4 GPUs, using torch 2.11.0 and transformers 5.22.2.

**Decoding.** We used greedy decoding (do_sample=False) with max_new_tokens=16.

**Resolution check.** We reran Qwen under condition C with the pixel cap raised to 512 × 28 × 28, using the original and reversed orders only. Accuracy increased slightly: from 41.6% to 43.8% overall, from 61.3% to 64.8% for two-option questions, and from 23.0% to 24.1% for four-option questions. The script (14_resolution_check.py) is in the repository.

**Log-probability analysis.** Conditions A, C and E were run once per cyclic rotation of the options, with the same prompts and frames (and, for Qwen and LLaVA, the same revisions and precision as in the main runs), but with one forward pass that returned the log-probabilities of the option letters at the first generated position (script 20_logprob_rerun.py). Condition E used eight uniform gray frames (128, 128, 128) at the size of the clip’s own first frame. The mean probability on the option letters was 0.997 (Qwen) and 0.9999 (LLaVA), and the most probable token was an option letter in every prompt. For Qwen and LLaVA, the unrotated order reproduced the earlier greedy answer for 100% of questions under A and C, except LLaVA under C (99.7%). For Qwen3-VL-8B the mean probability on the option letters was 0.999, and the most probable token was an option letter in every prompt. For MedGemma-4B the mean was 0.66 and the most probable token was an option letter in 68.8% of prompts; in the cases we inspected, the first token otherwise was “Based”. The MedGemma-4B scores are therefore conditional on the option letters and describe only part of its output.

## Supplementary Note 2. Positive control details

**Rendered prompts.** The wording was the same as in the main analysis. First order: “Select the best answer to the following echocardiography question. Question: Is color Doppler visible in the echocardiogram? A. Yes B. No Return only one letter: A or B.” Second order: the same text with A. No and B. Yes.

**Image placement and interface.** The frames were given as separate still images, not as a video input. The images were placed before the text in a single user turn. Condition A had no images, condition B had one image (frame f4) and condition C had eight images (frames f0 to f7).

**Frame selection.** Frame selection. Frames were sampled at the same positions as in the main analysis, with f4 corresponding to the midpoint of the clip. Frames were saved in JPEG format at a quality setting of 95.

**Labels.** A clip was labeled Yes if the view name was a Doppler view, the largest share of colored pixels over the eight frames was above 0.02 and the share in the midpoint frame was above 0.005. A clip was labeled No if the view was not a Doppler view and the largest share of colored pixels over the eight frames was below 0.005. Before sampling, 154 clips were labeled Yes, 423 No and 45 were excluded.

**Clip duration and frame rate.** For the 200 clips, the median duration was 2.60 s (IQR 2.27 to 3.03; range 0.76 to 7.53), the median frame rate was 30 frames per second (IQR 30 to 30; range 16 to 52), and the median number of frames was 78 (IQR 68 to 91; range 22 to 226). The median duration was 2.67 s for clips labeled Yes and 2.53 s for clips labeled No. For all 622 clips, the median duration was 2.57 s (IQR 2.20 to 3.00; range 0.76 to 21.23) and the median frame rate was 30 frames per second (range 16 to 85).

**Input dimensions.** Frame sizes (width × height) were $590 \times 590$ (180 clips), $1016 \times 708$ (13 clips) and $588 \times 588$ (7 clips). For Qwen (min_pixels 50,176; max_pixels 200,704), the resizing rule of the image processor gives $420 \times 420$ (225 visual tokens per image) for $590 \times 590$, $448 \times 448$ (256 tokens) for $588 \times 588$ and $532 \times 364$ (247 tokens) for $1016 \times 708$. These sizes were calculated from the rule and were not recorded during the run. LLaVA-OneVision-7B used its default preprocessing: one tile per image for condition C and the library default for a single image for condition B.

## Supplementary Note 3. Detailed methods

**Data audit.** Patient identifiers were extracted from the video paths as the letter p followed by eight digits. This gave 582 unique patients, of whom 38 contributed more than one question, so confidence intervals were obtained by resampling patients, except in Supplementary Table 7. An answer slot that was empty in the source data was not counted as an option. After every permutation we checked the correct answer. The correct-answer text changed in no question, and the stored correctness label matched our recomputed label in every row. These checks can be reproduced with 13_patient_multiplicity.py and 10_analyze_perm.py, which are available on GitHub.

**Frame positions and processing.** The eight frames were taken as described in Methods, so the last frame lies at 7/8 of the clip’s frame-index span; the one-frame condition used the fifth frame ($j = 4$). Qwen processed each image at its own resolution up to a pixel cap. For LLaVA-OneVision-7B, a single image was split into several tiles by the library’s default high-resolution handling, whereas each of several images was given one tile, so its one-frame and eight-frame conditions differ in effective resolution and number of visual tokens as well as in the number of frames. A higher-resolution check of Qwen under condition C, in the original and reversed orders only, is in Supplementary Note 1. The clips and frames were processed in a private cloud environment and stored in a password-protected folder; they are not shared.

**Donor selection.** For each question we chose a donor clip with the same view where possible; otherwise a clip with the same view group and the same imaging mode; otherwise the same view group; and otherwise the same view family. No donor came from the same patient. Selection was completed before inference with a fixed random seed (20261012), and the donor file was frozen and its SHA-256 hash saved. Matching was based only on view and imaging mode; it was not matched for image quality, acquisition details, or clinical findings.

**Answer-option orders. Every question** was given to the model separately in every order. The option texts stayed the same, and only their positions and letters changed; the prompt listed only the options that exist and kept the same letter format.

**Answer-content analyses.** Answer texts with fewer than five questions were pooled as other. The majority-answer baseline was calculated for questions with the same wording and the same options in at least five other patients; it is the most frequent correct answer among those patients, with ties shared equally. Ordinal items were questions whose options were all severity words with distinct ranks (for example normal, mild, moderate and severe). For Supplementary Table 4, a question was classed as matching when the most frequent correct answer among other patients equalled its reference answer and as differing when it did not; six questions with tied majorities were excluded. For Supplementary Table 5, each question’s frames were replaced, in every answer-option order, by those of each other patient in its template whose displayed option order was identical; the donor’s answer was scored against the question’s reference answer, and own and replaced accuracy used the same question–order pairs. The 290 recurring questions came from 19 question templates, with 5 to 49 other patients each (median 17). Each question’s majority baseline was calculated once from all other patients and was not recomputed within bootstrap samples. Confidence intervals came from the patient-clustered bootstrap.

**Holm families.** The primary family contained C vs A over all questions for both models (2 tests). The secondary family contained C vs A in the two-option, three- or four-option, and four-option-only strata for both models (6 tests). The condition B family contained B vs A and C vs B in all four strata (all questions and the three above) for both models (16 tests). The exploratory family contained D vs C for Qwen only in the same four strata (4 tests). The sign-flip test summed the differences of all questions from each patient into one unit and flipped the sign of each unit at random; k is the number of flips whose absolute summed difference was at least as large as the observed one, and $R = 20{,}000$.

**Log-probability analyses.** Order-averaged accuracy used the option with the highest log-probability in each rotation. For the de-biased answer, each option’s log-probability was normalized over the available letters, averaged across rotations, and the highest was chosen. Consistency across orders is the share of pairs of rotations in which the same answer text was chosen. For yes/no items, the score $\log P(\text{yes}) - \log P(\text{no})$ was averaged over the two orders; the AUROC used 2,000 patient-clustered bootstrap resamples, and balanced accuracy used a threshold of 0.

**View-recognition task.** Clips were taken from the view metadata (view group apical four-chamber or parasternal long-axis); Doppler views were excluded, and a clip was kept only if the largest share of colored pixels (saturation above 0.45 and value above 0.25) in its eight frames was below 0.005.

One clip per patient and view was drawn at random (seed 20261209). Only 76 clips per view met these criteria, giving 152 clips from 150 patients and 912 runs per model (152 clips × 2 option orders × 3 conditions). The question was “Which echocardiographic view is shown?” with the options “Apical four-chamber” and “Parasternal long-axis”, in both orders, and the answer was read from the log-probabilities of the letters A and B. The mean probability on the two letters was 0.9998 (LLaVA) and 0.9970 (Qwen), and the most probable token was a letter in every run. AUROC was computed for the score log P(four-chamber) − log P(long-axis), with 2,000 patient-clustered bootstrap resamples.

### Supplementary Table 1. Correct answer text by question type and position of the correct answer in the original order

| Question type | Correct answer text | Position A | Position B | Position C | Position D | Total |
|---|---|---|---|---|---|---|
| 2-option | yes | 143 | 0 | – | – | 143 |
| | no | 0 | 153 | – | – | 153 |
| | Other (fewer than 5 questions) | 3 | 2 | – | – | 5 |
| | **All** | **146** | **155** | **–** | **–** | **301** |
| **3-option** | **All** | **0** | **1** | **0** | **–** | **1** |
| 4-option | normal | 8 | 0 | 0 | 0 | 8 |
| | mild | 0 | 148 | 0 | 0 | 148 |
| | mild/moderate | 0 | 13 | 0 | 0 | 13 |
| | moderate | 0 | 0 | 57 | 0 | 57 |
| | moderate/severe | 0 | 0 | 7 | 0 | 7 |
| | severe | 0 | 0 | 0 | 21 | 21 |
| | 55% | 0 | 2 | 3 | 0 | 5 |
| | 65% | 0 | 4 | 3 | 0 | 7 |
| | 75% | 0 | 4 | 1 | 0 | 5 |
| | Other (fewer than 5 questions) | 0 | 30 | 19 | 0 | 49 |
| | **All** | **8** | **201** | **90** | **21** | **320** |

Number of questions. Question type is the number of answer options. Answer texts with fewer than five questions are pooled as other. The positions are those of the original order, in which the named severity terms and the yes/no answers always had the same position (for example, mild was always option B); the percentage answers (55%, 65% and 75%) occurred at both B and C.

### Supplementary Table 2. Majority-answer baseline from other patients compared with model accuracy on recurring questions

| Questions | n | Model | Condition | Model accuracy, % (95% CI) | Majority baseline, % (95% CI) | Model minus baseline, pp (95% CI) |
|---|---|---|---|---|---|---|
| All recurring | 290 | Qwen | A | 62.2 (57.6–66.8) | 82.4 (78.0–86.8) | −20.2 (−25.5 to −15.0) |
| | | | C | 47.4 (42.1–52.6) | | −35.0 (−41.5 to −28.5) |
| | | LLaVA | A | 58.4 (54.0–62.9) | | −24.0 (−29.4 to −18.7) |
| | | | C | 44.1 (39.2–49.0) | | −38.4 (−44.9 to −31.7) |
| Two-option | 167 | Qwen | A | 85.3 (80.2–90.0) | 91.0 (86.5–95.1) | −5.7 (−10.9 to −0.5) |
| | | | C | 67.1 (59.9–73.9) | | −24.0 (−32.2 to −15.7) |
| | | LLaVA | A | 81.1 (76.1–85.8) | | −9.9 (−15.7 to −4.2) |
| | | | C | 64.1 (57.5–70.6) | | −26.9 (−34.8 to −18.9) |
| Four-option | 123 | Qwen | A | 30.8 (26.7–34.9) | 70.7 (62.9–78.7) | −40.0 (−48.9 to −31.0) |
| | | | C | 20.6 (16.2–25.3) | | −50.1 (−59.8 to −40.3) |
| | | LLaVA | A | 27.5 (24.2–30.9) | | −43.2 (−52.1 to −34.1) |
| | | | C | 16.9 (12.9–21.2) | | −53.9 (−64.6 to −42.9) |

Recurring questions are those with the same wording and the same set of options in at least five other patients. The baseline for each question is the most frequent correct answer among the questions of those other patients, with ties sharing the credit equally. Model accuracy is order-averaged on the same questions (A = text only; C = eight frames). pp = percentage points. 95% CIs from a patient-clustered bootstrap (10,000 resamples). Qwen = Qwen2.5-VL-7B; LLaVA = LLaVA-OneVision-7B.

**Supplementary Table 3. Accuracy in ascending and descending severity order compared with the mean over all orders, ordinal items**

| Model | Condition | Ascending order, % | Descending order, % | Mean over all orders, % | Ascending minus mean, pp | Descending minus mean, pp |
|---|---|---|---|---|---|---|
| Qwen | A | 19.9 (15.1–25.1) | 38.7 (32.8–44.5) | 32.3 (28.9–35.8) | −12.4 (−16.5 to −8.2) | +6.3 (+1.3 to +11.3) |
| | C | 18.4 (13.8–23.3) | 22.3 (17.4–27.3) | 26.4 (22.9–30.1) | −8.0 (−11.2 to −4.8) | −4.1 (−8.1 to −0.2) |
| LLaVA | A | 46.9 (40.7–53.0) | 9.8 (6.3–13.4) | 28.3 (26.0–30.6) | +18.6 (+13.2 to +24.0) | −18.5 (−21.7 to −15.2) |
| | C | 31.2 (25.8–36.9) | 11.3 (7.6–15.3) | 22.2 (19.2–25.2) | +9.1 (+4.8 to +13.6) | −10.8 (−14.1 to −7.5) |

Ordinal items are questions whose options were all severity words with distinct ranks ($n = 256$: 254 four-option, one three-option and one two-option question). Ascending and descending are the orders from least to most severe and the reverse; the mean is over all orders (24 for four-option questions) on the same items. A = text only; C = eight frames. Values are accuracy (%) with 95% CIs from a patient-clustered bootstrap (10,000 resamples), and differences in percentage points (pp). For the 254 four-option items alone, all values were within 1 point of those shown. Qwen = Qwen2.5-VL-7B; LLaVA = LLaVA-OneVision-7B.

**Supplementary Table 4. Change from text only to eight frames in recurring questions, by whether the majority answer matched the reference answer**. Six four-option questions with tied majority answers were excluded.

| Questions | Group | n | Model | Text only, % (95% CI) | Eight frames, % (95% CI) | Eight frames minus text only, pp (95% CI) |
|---|---|---|---|---|---|---|
| All recurring | Matches | 238 | Qwen | 68.1 (63.4–72.8) | 49.3 (43.4–55.1) | −18.8 (−23.8 to −14.1) |
| | Differs | 46 | | 35.1 (24.8–46.5) | 38.8 (26.6–51.4) | +3.6 (−4.9 to +13.3) |
| | Differs minus matches | | | | | +22.4 (+12.6 to +33.3) |
| | Matches | 238 | LLaVA | 62.6 (57.8–67.2) | 43.7 (38.1–49.2) | −18.8 (−22.7 to −15.1) |
| | Differs | 46 | | 39.3 (29.6–49.7) | 47.1 (36.0–58.6) | +7.8 (+3.9 to +12.2) |
| | Differs minus matches | | | | | +26.6 (+21.2 to +32.4) |
| Four-option | Matches | 86 | Qwen | 31.0 (27.2–34.9) | 17.9 (13.8–22.2) | −13.1 (−19.1 to −7.2) |
| | Differs | 31 | | 29.6 (20.5–39.9) | 25.3 (14.0–37.6) | −4.3 (−11.9 to +4.0) |
| | Differs minus matches | | | | | +8.8 (−0.9 to +18.9) |
| | Matches | 86 | LLaVA | 25.4 (22.5–28.3) | 8.2 (6.1–10.4) | −17.2 (−20.2 to −14.3) |
| | Differs | 31 | | 30.9 (22.5–39.7) | 37.6 (27.1–48.5) | +6.7 (+3.2 to +10.5) |
| | Differs minus matches | | | | | +23.9 (+19.3 to +28.8) |

Recurring questions are those with the same wording and options in at least five other patients (290); six with tied majorities are excluded. Matches: the most frequent correct answer among other patients equals the reference answer; differs: it does not. Values are order-averaged accuracy (%) or differences in percentage points (pp) with 95% CIs from resampling patients. The differing group is small and is defined by the reference answer, so the comparison is descriptive.

**Supplementary Table 5. Eight-frame accuracy with each question’s own frames and with the frames of other patients given the identical prompt, recurring questions**

| Questions | Model | n | Own frames, % (95% CI) | Other patients’ frames, % (95% CI) | Other minus own, pp (95% CI) | Text only, % |
|---|---|---|---|---|---|---|
| All recurring | Qwen | 290 | 47.4 (42.1–52.6) | 47.6 (42.9–52.3) | +0.2 (−2.1 to +2.5) | 62.2 |
| | LLaVA | 290 | 44.1 (39.2–49.0) | 44.2 (39.7–48.7) | +0.2 (−2.1 to +2.4) | 58.4 |
| Four-option | Qwen | 123 | 20.6 (16.2–25.3) | 21.2 (17.0–25.6) | +0.6 (−1.1 to +2.3) | 30.8 |
| | LLaVA | 123 | 16.9 (12.9–21.2) | 17.2 (13.3–21.5) | +0.4 (−0.5 to +1.3) | 27.5 |

Recurring questions are those with the same wording and options in at least five other patients. Values are order-averaged accuracy (%) with 95% CIs from resampling patients; the difference is other patients’ frames minus own frames, in percentage points. Donors were not matched on view. Text only is shown for reference.

**Supplementary Table 6.** Accuracy across answer-option orders, four-option questions

| Model, condition | Orders | Mean | SD | Min | Max | Range |
| --- | --- | --- | --- | --- | --- | --- |
| Qwen A | 24 | 30.3 | 9.0 | 17.2 | 52.5 | 35.3 |
| Qwen B | 24 | 24.3 | 8.3 | 14.1 | 40.0 | 25.9 |
| Qwen C | 24 | 25.0 | 5.6 | 18.4 | 36.9 | 18.4 |
| Qwen D | 24 | 25.5 | 5.7 | 18.4 | 37.2 | 18.8 |
| LLaVA A | 24 | 27.8 | 14.0 | 7.2 | 55.0 | 47.8 |
| LLaVA B | 24 | 24.4 | 8.5 | 10.0 | 38.4 | 28.4 |
| LLaVA C | 24 | 24.2 | 7.6 | 10.9 | 35.9 | 25.0 |

Accuracy (%) per order, four-option questions (n=320; 24 orders). A = text only; B = one frame; C = eight frames; D = eight frames from a different patient (Qwen only). Qwen = Qwen2.5-VL-7B; LLaVA = LLaVA-OneVision-7B.

**Supplementary Table 7.** Consistency of answers across the 24 orders, four-option questions

| Model, condition | n; always correct, % (95% CI) | Always wrong, % (95% CI) | Mixed, % (95% CI) | Same content in ≥90% of orders, % (95% CI) | Mean modal share, % |
| --- | --- | --- | --- | --- | --- |
| Qwen A | 320 4.7 (2.6–7.6) | 19.4 (15.2–24.1) | 75.9 (70.9–80.5) | 17.8 (13.8–22.5) | 68.6 |
| Qwen B | 320 2.8 (1.3–5.3) | 32.8 (27.7–38.3) | 64.4 (58.9–69.6) | 22.8 (18.3–27.8) | 68.9 |
| Qwen C | 320 2.2 (0.9–4.5) | 37.5 (32.2–43.1) | 60.3 (54.7–65.7) | 26.9 (22.1–32.1) | 74.1 |
| Qwen D | 320 1.9 (0.7–4.0) | 34.7 (29.5–40.2) | 63.4 (57.9–68.7) | 29.4 (24.4–34.7) | 72.7 |
| LLaVA A | 320 0.0 (0.0–1.1) | 5.0 (2.9–8.0) | 95.0 (92.0–97.1) | 4.7 (2.6–7.6) | 51.1 |
| LLaVA B | 320 1.2 (0.3–3.2) | 21.9 (17.5–26.8) | 76.9 (71.9–81.4) | 9.7 (6.7–13.5) | 60.1 |
| LLaVA C | 320 1.2 (0.3–3.2) | 27.5 (22.7–32.7) | 71.2 (66.0–76.1) | 15.0 (11.3–19.4) | 63.4 |

Percentage of the 320 four-option questions (exact Clopper–Pearson 95% CI; patient clustering is not taken into account).

**Supplementary Table 8. Answers changed between conditions on identical question–order pairs: text only to own frames (A to C, both models) and own to different-patient frames (C to D, Qwen)**

| Model, comparison | Question type | n | Wrong to right | Right to wrong | Wrong to different wrong | Answers changed, % (95% CI) | Net change |
| --- | --- | --- | --- | --- | --- | --- | --- |
| Qwen, A → C | all | 622 | 9.6 | 17.7 | 8.7 | 35.9 (33.4–38.4) | −8.1 |
| | 2-option | 301 | 8.8 | 19.8 | 0.0 | 28.6 (24.4–32.9) | −11.0 |
| | 4-option only | 320 | 10.3 | 15.6 | 16.8 | 42.8 (40.4–45.2) | −5.3 |
| LLaVA, A → C | all | 622 | 4.8 | 13.9 | 3.8 | 22.5 (20.7–24.5) | −9.1 |
| | 2-option | 301 | 3.8 | 18.6 | 0.0 | 22.4 (18.9–26.2) | −14.8 |
| | 4-option only | 320 | 5.8 | 9.4 | 7.4 | 22.6 (21.0–24.3) | −3.6 |
| Qwen, C → D | all | 622 | 4.8 | 3.8 | 2.2 | 10.8 (9.3–12.4) | +1.0 |
| | 2-option | 301 | 5.5 | 4.0 | 0.0 | 9.5 (6.7–12.4) | +1.5 |
| | 4-option only | 320 | 4.1 | 3.7 | 4.3 | 12.1 (10.7–13.6) | +0.5 |

Values are percentages of question–order pairs, averaged within each question before pooling across questions (n = questions). Pairs are identical questions in identical answer-option orders: 8,288 pairs for all questions, 602 for two-option and 7,680 for four-option questions, for each comparison. Wrong to different wrong means both answers were wrong but different letters; answers changed is the sum of the three transitions, and net change (wrong to right minus right to wrong) equals the difference in accuracy. 95% CI by patient-clustered bootstrap (582 patients, 10,000 resamples). A = text only; C = own eight frames; D = eight frames from a different patient (Qwen only).

**Supplementary Table 9.** Output counts by analysis stage

| Stage | Model | Files | Outputs | Parsed OK |
|---|---|---|---|---|
| Original order | Qwen | 1 | 2,488 | 2,488 (100.0%) |
| Original order | LLaVA | 1 | 1,866 | 1,866 (100.0%) |
| Reversed order | Qwen | 2 | 2,488 | 2,488 (100.0%) |
| Reversed order | LLaVA | 1 | 1,866 | 1,866 (100.0%) |
| Further orders (up to 22 per question) | Qwen | 44 | 28,176 | 28,176 (100.0%) |
| Further orders (up to 22 per question) | LLaVA | 44 | 21,132 | 21,132 (100.0%) |
| Original order, both models | | 2 | 4,354 | 4,354 (100.0%) |
| Reversed order, both models | | 3 | 4,354 | 4,354 (100.0%) |
| Further orders, both models | | 88 | 49,308 | 49,308 (100.0%) |
| All stages | | 93 | 58,016 | 58,016 (100.0%) |

**Supplementary Table 10.** Predicted letter shares and accuracy by position of the correct answer, four-option questions

| Model, condition | Outputs | Pred A | Pred B | Pred C | Pred D | Acc. if A | Acc. if B | Acc. if C | Acc. if D |
|---|---|---|---|---|---|---|---|---|---|
| Qwen A | 7,680 | 25.7 | 14.8 | 33.5 | 25.9 | 28.1 | 16.9 | 44.4 | 31.7 |
| Qwen B | 7,680 | 19.2 | 26.6 | 32.0 | 22.2 | 9.3 | 25.4 | 36.4 | 26.2 |
| Qwen C | 7,680 | 17.3 | 21.7 | 28.6 | 32.4 | 10.7 | 20.9 | 31.1 | 37.2 |
| Qwen D | 7,680 | 17.3 | 22.1 | 28.2 | 32.4 | 10.7 | 21.5 | 31.0 | 38.6 |
| LLaVA A | 7,680 | 63.5 | 17.4 | 12.6 | 6.5 | 66.7 | 20.0 | 15.7 | 8.9 |
| LLaVA B | 7,680 | 52.7 | 20.7 | 18.2 | 8.3 | 49.4 | 20.3 | 19.4 | 8.7 |
| LLaVA C | 7,680 | 50.7 | 20.7 | 18.6 | 10.0 | 47.1 | 20.8 | 19.3 | 9.6 |

Predicted-letter shares (Pred) and accuracy by position of the correct answer (Acc. if A to D), in %; 24 orders, 320 questions.

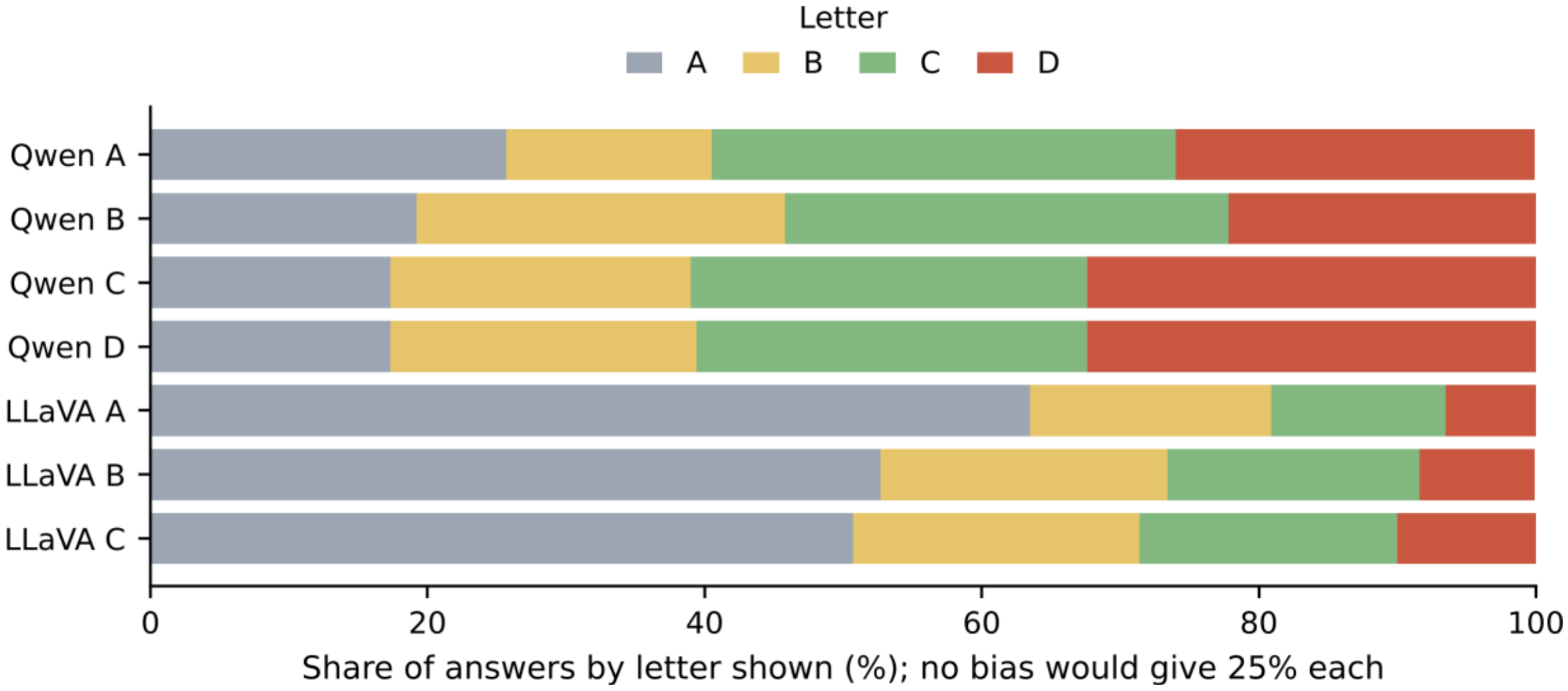

**Supplementary Figure 1. Share of answers given as each option letter (A to D), four-option questions.**

Letters are the option letters shown to the model; all 24 orders.

**Supplementary Table 11.** Two-option accuracy in the original and reversed orders

| Model, condition | Original | Reversed |
| --- | --- | --- |
| Qwen A | 80.4 | 64.1 |
| Qwen B | 50.5 | 49.2 |
| Qwen C | 62.5 | 60.1 |
| Qwen D | 64.1 | 61.5 |
| LLaVA A | 79.1 | 76.1 |
| LLaVA B | 65.8 | 57.1 |
| LLaVA C | 65.4 | 60.1 |

Accuracy (%), two-option questions (n=301). A = text only; B = one frame; C = eight frames; D = eight frames from a different patient (Qwen only). Qwen = Qwen2.5-VL-7B; LLaVA = LLaVA-OneVision-7B.

**Supplementary Table 12. Predicted-yes rate, sensitivity and specificity for the 296 yes/no items, by model and condition**

| Model | Condition | Predicted-yes rate, % (95% CI) | Sensitivity, % (95% CI) | Specificity, % (95% CI) |
| --- | --- | --- | --- | --- |
| LLaVA | A, text only | 40.7 (36.0–45.4) | 69.2 (63.2–75.2) | 85.9 (81.8–89.9) |
| LLaVA | B, one frame | 40.2 (35.7–44.7) | 51.7 (45.4–58.0) | 70.6 (64.3–76.7) |
| LLaVA | C, eight frames | 39.2 (34.5–43.9) | 52.1 (45.3–58.8) | 72.9 (66.7–78.9) |
| Qwen | A, text only | 26.9 (22.6–31.1) | 49.7 (43.3–55.9) | 94.4 (91.0–97.4) |
| Qwen | B, one frame | 15.2 (11.3–19.3) | 14.0 (8.6–19.8) | 83.7 (77.7–89.2) |
| Qwen | C, eight frames | 34.3 (29.1–39.5) | 45.8 (38.1–53.3) | 76.5 (69.8–83.0) |
| Qwen | D, eight frames, different patient | 35.5 (30.3–40.6) | 48.3 (40.5–55.8) | 76.5 (69.9–82.7) |

Yes/no items are questions whose two options were yes and no (143 with the answer yes, 153 with the answer no). Values are averaged over the answer-option orders within each question, then over questions; 95% CIs are from a patient-clustered bootstrap. Sensitivity is the share of yes answers among questions whose reference answer is yes, and specificity is the share of no answers among questions whose reference answer is no. Qwen = Qwen2.5-VL-7B; LLaVA = LLaVA-OneVision-7B.

**Supplementary Table 13. Accuracy with text only, eight echocardiogram frames and eight gray frames, by scoring method**

| Model | Questions | n | Measure | A text only | C eight frames | E eight gray frames |
|---|---|---|---|---|---|---|
| Qwen | All | 622 | Order-averaged | 49.8 (46.5–53.0) | 41.7 (38.2–45.1) | 50.7 (47.2–54.1) |
| | | | De-biased | 48.1 (44.1–52.0) | 38.4 (34.6–42.3) | 47.7 (43.8–51.7) |
| | Two-option | 301 | Order-averaged | 72.3 (67.8–76.6) | 61.3 (55.9–66.4) | 76.7 (72.1–81.2) |
| | | | De-biased | 73.4 (68.2–78.3) | 61.8 (56.3–67.1) | 75.1 (70.1–79.9) |
| | Four-option | 320 | Order-averaged | 28.6 (25.2–32.0) | 23.2 (20.0–26.6) | 26.2 (22.9–29.5) |
| | | | De-biased | 24.1 (19.5–28.7) | 16.6 (12.6–20.8) | 22.2 (17.6–26.8) |
| LLaVA | All | 622 | Order-averaged | 52.0 (49.2–54.9) | 42.3 (39.2–45.4) | 56.8 (53.7–59.9) |
| | | | De-biased | 49.4 (45.4–53.2) | 41.2 (37.3–45.0) | 58.2 (54.3–62.1) |
| | Two-option | 301 | Order-averaged | 77.6 (73.7–81.2) | 62.5 (57.7–67.0) | 79.4 (74.8–83.8) |
| | | | De-biased | 79.4 (74.6–83.9) | 63.5 (57.9–68.8) | 80.1 (75.3–84.6) |
| | Four-option | 320 | Order-averaged | 28.1 (25.9–30.4) | 23.5 (20.6–26.6) | 35.5 (33.0–38.2) |
| | | | De-biased | 21.2 (16.9–25.8) | 20.3 (15.9–24.8) | 37.5 (32.4–42.7) |
| Qwen3-VL | All | 622 | Order-averaged | 34.0 (30.7–37.3) | 37.1 (33.8–40.4) | 45.8 (42.1–49.6) |
| | | | De-biased | 34.9 (31.1–38.6) | 35.7 (31.8–39.5) | 45.8 (41.9–49.9) |
| | Two-option | 301 | Order-averaged | 47.8 (42.6–53.0) | 59.3 (54.4–64.1) | 75.9 (70.9–80.8) |
| | | | De-biased | 50.8 (45.2–56.5) | 59.8 (54.1–65.4) | 76.1 (71.0–81.1) |
| | Four-option | 320 | Order-averaged | 21.1 (17.6–24.5) | 16.4 (13.4–19.5) | 17.6 (14.4–20.8) |
| | | | De-biased | 20.0 (15.7–24.4) | 13.1 (9.5–17.0) | 17.5 (13.5–21.7) |
| MedGemma | All | 622 | Order-averaged | 51.1 (48.2–53.9) | 50.0 (47.2–52.9) | 49.2 (45.9–52.5) |
| | | | De-biased | 60.1 (56.1–64.0) | 51.9 (48.0–55.9) | 44.9 (40.9–48.9) |
| | Two-option | 301 | Order-averaged | 70.4 (66.5–74.3) | 64.1 (59.2–68.9) | 77.6 (72.8–82.1) |
| | | | De-biased | 81.7 (77.2–86.0) | 67.4 (62.1–72.7) | 75.7 (70.6–80.7) |
| | Four-option | 320 | Order-averaged | 32.9 (30.0–35.7) | 37.0 (34.2–39.6) | 22.5 (20.4–24.7) |
| | | | De-biased | 40.0 (34.5–45.4) | 37.5 (32.0–42.9) | 15.6 (11.7–19.8) |

Log-probability analysis with cyclic rotations of the options. Values are accuracy (%) with 95% CIs from resampling patients. Order-averaged: the highest-scoring option in each rotation, averaged over rotations; de-biased: one answer per question from the log-probabilities averaged over rotations. A = text only; C = eight frames; E = eight uniform gray frames. Chance is 50% for two-option and 25% for four-option questions. Qwen = Qwen2.5-VL-7B; LLaVA = LLaVA-OneVision-7B; Qwen3-VL = Qwen3-VL-8B; MedGemma = MedGemma-4B.

**Supplementary Table 14. Differences in accuracy between eight echocardiogram frames, eight gray frames and text only**

| Model | Questions | Measure | C − A | C − E | E − A |
|---|---|---|---|---|---|
| Qwen | All | Order-averaged | −8.1 (−11.2 to −5.1) | −9.0 (−11.7 to −6.4) | +0.9 (−0.7 to +2.4) |
| | | De-biased | −9.6 (−13.5 to −5.8) | −9.3 (−12.7 to −5.9) | −0.3 (−2.7 to +2.1) |
| | Two-option | Order-averaged | −11.0 (−16.2 to −5.8) | −15.4 (−20.0 to −11.0) | +4.5 (+1.8 to +7.1) |
| | | De-biased | −11.6 (−17.1 to −6.1) | −13.3 (−18.1 to −8.6) | +1.7 (−1.6 to +4.9) |
| | Four-option | Order-averaged | −5.4 (−8.6 to −2.1) | −3.0 (−5.7 to −0.2) | −2.4 (−4.0 to −0.8) |
| | | De-biased | −7.5 (−12.7 to −2.2) | −5.6 (−10.3 to −0.9) | −1.9 (−5.2 to +1.5) |
| LLaVA | All | Order-averaged | −9.7 (−12.2 to −7.3) | −14.4 (−17.5 to −11.3) | +4.8 (+2.9 to +6.7) |
| | | De-biased | −8.2 (−11.4 to −5.1) | −17.0 (−21.2 to −13.0) | +8.8 (+5.4 to +12.3) |
| | Two-option | Order-averaged | −15.1 (−19.3 to −11.1) | −16.9 (−22.2 to −11.7) | +1.8 (−1.4 to +5.1) |
| | | De-biased | −15.9 (−21.2 to −11.0) | −16.6 (−22.9 to −10.6) | +0.7 (−3.3 to +4.7) |
| | Four-option | Order-averaged | −4.6 (−7.2 to −2.1) | −12.0 (−15.6 to −8.6) | +7.4 (+5.3 to +9.7) |
| | | De-biased | −0.9 (−4.6 to +2.7) | −17.2 (−22.9 to −11.6) | +16.2 (+10.7 to +21.8) |
| Qwen3-VL | All | Order-averaged | +3.1 (−0.3 to +6.7) | −8.6 (−12.0 to −5.3) | +11.8 (+7.3 to +16.4) |
| | | De-biased | +0.8 (−3.2 to +4.7) | −10.1 (−13.9 to −6.3) | +10.9 (+6.4 to +15.6) |
| | Two-option | Order-averaged | +11.5 (+4.9 to +18.1) | −16.6 (−22.9 to −10.4) | +28.1 (+19.5 to +36.8) |
| | | De-biased | +9.0 (+1.7 to +16.3) | −16.3 (−23.0 to −9.5) | +25.2 (+16.3 to +34.2) |
| | Four-option | Order-averaged | −4.7 (−7.0 to −2.4) | −1.2 (−3.6 to +1.3) | −3.5 (−5.8 to −1.3) |
| | | De-biased | −6.9 (−10.6 to −3.4) | −4.4 (−8.1 to −0.9) | −2.5 (−5.0 to 0.0) |
| MedGemma | All | Order-averaged | −1.0 (−4.0 to +1.9) | +0.9 (−2.3 to +4.1) | −1.9 (−4.4 to +0.6) |
| | | De-biased | −8.2 (−12.8 to −3.7) | +7.1 (+2.5 to +11.6) | −15.3 (−19.2 to −11.2) |
| | Two-option | Order-averaged | −6.3 (−11.4 to −1.4) | −13.5 (−18.5 to −8.3) | +7.1 (+2.8 to +11.4) |
| | | De-biased | −14.3 (−19.8 to −9.0) | −8.3 (−14.4 to −2.4) | −6.0 (−10.9 to −1.2) |
| | Four-option | Order-averaged | +4.1 (+0.8 to +7.3) | +14.5 (+11.5 to +17.4) | −10.4 (−12.8 to −8.0) |
| | | De-biased | −2.5 (−9.9 to +4.7) | +21.9 (+15.7 to +28.0) | −24.4 (−30.4 to −18.2) |

Differences in percentage points (95% CI from resampling patients; first-named minus second-named condition) from the same analysis as Supplementary Table 13. C − A: eight frames minus text only; C − E: eight frames minus eight gray frames; E − A: gray frames minus text only. No multiplicity adjustment. Qwen = Qwen2.5-VL-7B; LLaVA = LLaVA-OneVision-7B; Qwen3-VL = Qwen3-VL-8B; MedGemma = MedGemma-4B.

**Supplementary Table 15. Consistency across answer-option orders and discrimination on yes/no items**

| Model | Measure | A text only | C eight frames | E eight gray frames |
|---|---|---|---|---|
| Qwen | Consistency across orders, all questions (%) | 65.4 (62.4–68.4) | 79.3 (76.9–81.6) | 75.8 (73.3–78.4) |
| | Consistency, four-option questions (%) | 53.3 (49.8–56.7) | 67.1 (64.1–70.1) | 59.4 (56.1–62.7) |
| | AUROC, yes/no items | 0.806 (0.748–0.857) | 0.658 (0.593–0.721) | 0.833 (0.780–0.881) |
| | Balanced accuracy at threshold 0, yes/no items (%) | 73.3 | 61.6 | 74.9 |
| LLaVA | Consistency across orders, all questions (%) | 51.1 (47.6–54.6) | 61.6 (58.5–64.9) | 62.8 (59.6–66.0) |
| | Consistency, four-option questions (%) | 30.9 (27.4–34.5) | 48.5 (45.0–52.1) | 32.9 (29.4–36.5) |
| | AUROC, yes/no items | 0.880 (0.835–0.921) | 0.709 (0.649–0.767) | 0.896 (0.853–0.936) |
| | Balanced accuracy at threshold 0, yes/no items (%) | 79.5 | 63.6 | 79.4 |
| Qwen3-VL | Consistency across orders, all questions (%) | 78.8 (76.0–81.4) | 72.9 (69.9–75.8) | 85.2 (83.1–87.2) |
| | Consistency, four-option questions (%) | 73.1 (69.4–76.6) | 72.0 (68.5–75.4) | 74.2 (71.1–77.2) |
| | AUROC, yes/no items | 0.665 (0.598–0.724) | 0.613 (0.549–0.676) | 0.936 (0.904–0.963) |
| | Balanced accuracy at threshold 0, yes/no items (%) | 52.0 | 59.8 | 75.6 |
| MedGemma | Consistency across orders, all questions (%) | 50.2 (47.1–53.5) | 57.0 (54.2–60.0) | 65.8 (63.2–68.6) |
| | Consistency, four-option questions (%) | 37.7 (35.0–40.5) | 37.1 (35.2–39.0) | 40.4 (38.3–42.4) |
| | AUROC, yes/no items | 0.819 (0.767–0.867) | 0.732 (0.672–0.787) | 0.888 (0.849–0.923) |
| | Balanced accuracy at threshold 0, yes/no items (%) | 81.6 | 66.9 | 75.3 |

Consistency is the share of pairs of rotations in which the same answer text was chosen (622 questions; 320 four-option questions). For the 296 yes/no items, AUROC is for the score $\log P(\text{yes}) - \log P(\text{no})$ averaged over the two orders, with 95% CIs from 2,000 patient-clustered bootstrap resamples; balanced accuracy is the mean of sensitivity and specificity at a threshold of 0. A = text only; C = eight frames; E = eight uniform gray frames. Qwen = Qwen2.5-VL-7B; LLaVA = LLaVA-OneVision-7B; Qwen3-VL = Qwen3-VL-8B; MedGemma = MedGemma-4B. For MedGemma, the option letters held only part of the probability (Supplementary Note 1), so its scores are conditional on the option letters.

**Supplementary Table 16. View-recognition task on clips without color: apical four-chamber versus parasternal long-axis**

| Model | Condition | Accuracy (%) | Share of answers “A” (%) | AUROC (95% CI) |
| --- | --- | --- | --- | --- |
| Qwen | A text only | 50.0 | 50.0 | 0.500 |
| | B one frame | 50.0 | 50.0 | 0.602 (0.512–0.690) |
| | C eight frames | 50.0 | 50.0 | 0.580 (0.487–0.672) |
| LLaVA | A text only | 50.0 | 100.0 | 0.500 |
| | B one frame | 51.0 | 99.0 | 0.471 (0.380–0.566) |
| | C eight frames | 45.7 | 77.3 | 0.379 (0.288–0.467) |

152 clips (76 per view) from 150 patients, 912 runs per model (two option orders). Accuracy is the share of correct answers over the two orders. Share of answers “A” is the percentage of runs in which the model chose letter A. AUROC is for log P(four-chamber) − log P(long-axis), with 95% CIs from 2,000 patient-clustered bootstrap resamples. Qwen chose the text “Apical four-chamber” in every run in all three conditions (accuracy 100% on four-chamber and 0% on long-axis clips). Accuracy 95% CIs: 42.2 to 57.9 for Qwen in each condition; 40.4 to 51.0 for LLaVA with eight frames. For LLaVA with eight frames, accuracy was 68.4% on four-chamber and 23.0% on long-axis clips. Differences in LLaVA accuracy (percentage points, 95% CI): eight frames minus text only −4.3 (−9.6 to +1.0); one frame minus text only +1.0 (0.0 to +2.3); eight frames minus one frame −5.3 (−10.5 to 0.0). All differences for Qwen were 0.0.

**Supplementary Table 17. Positive control: accuracy in identifying color Doppler, by model and condition**

| Model | Condition | Clips (Yes / No) | Accuracy, % (95% CI) | Answered Yes, % | Not parsed, % |
| --- | --- | --- | --- | --- | --- |
| Qwen | A (text only) | 200 (100 / 100) | 50.0 (fixed by design) | 100.0 | 0.0 |
| | B (one frame) | 200 (100 / 100) | 99.0 (97.5–100.0) | 49.0 | 0.0 |
| | C (eight frames) | 200 (100 / 100) | 99.5 (98.5–100.0) | 49.5 | 0.0 |
| LLaVA | A (text only) | 200 (100 / 100) | 50.0 (fixed by design) | 100.0 | 0.0 |
| | B (one frame) | 200 (100 / 100) | 97.3 (95.5–98.8) | 50.8 | 0.0 |
| | C (eight frames) | 200 (100 / 100) | 98.0 (96.3–99.3) | 51.0 | 0.0 |

Accuracy is the mean over the two answer-option orders for each clip, with 95% CIs from a patient-clustered bootstrap (10,000 resamples, seed 20261102). Each condition used the same 200 clips (100 with and 100 without color Doppler). Answered Yes is the share of answers that were Yes. A = text only; B = one frame; C = eight frames. Qwen = Qwen2.5-VL-7B; LLaVA = LLaVA-OneVision-7B.

**Supplementary Table 18.** Accuracy by manual review rating (70 cases). Levels are as recorded; “Maybe” excludes five cases rated “partly unclear” and one rated “Yes/Maybe”.

| Group (cases) | n | Qwen A | Qwen C | Qwen C−A | LLaVA A | LLaVA C | LLaVA C−A |
| --- | --- | --- | --- | --- | --- | --- | --- |
| All reviewed cases | 70 | 45.7 | 46.0 | +0.3 | 52.5 | 45.5 | −7.0 |
| Finding visible = Yes | 39 | 39.3 | 45.6 | +6.3 | 50.5 | 49.6 | −1.0 |
| Finding visible = Maybe (as recorded) | 22 | 63.8 | 53.4 | −10.4 | 63.6 | 46.2 | −17.4 |
| Coverage = Yes | 40 | 40.1 | 41.9 | +1.8 | 50.4 | 46.9 | −3.5 |
| Coverage = Partial | 26 | 54.3 | 51.4 | −2.9 | 58.3 | 45.4 | −13.0 |
| Clip matches question and reference OK | 48 | 41.5 | 41.0 | −0.5 | 51.3 | 42.4 | −8.9 |

Order-averaged accuracy (%) in the 70 manually reviewed cases, by review rating; C−A is in percentage points. A = text only; C = eight frames. The cases were selected by outcome group, not at random from all questions, so these figures are descriptive only; no confidence intervals or tests are given. Groups with fewer than five cases are not shown. Accuracy in all 622 questions was 50.6% (A) and 42.5% (C) for Qwen, and 51.9% and 42.8% for LLaVA.

**Supplementary Table 19.** Manual review ratings as recorded (unpooled), 70 cases

| Rating | Label as recorded | n |
|---|---|---|
| Finding visible | Yes | 39 |
| | Maybe | 22 |
| | partly unclear | 5 |
| | No | 3 |
| | Yes/Maybe | 1 |
| Frame quality | Good | 22 |
| | Fair | 19 |
| | OK | 18 |
| | Poor | 7 |
| | Poor/OK | 2 |
| | Good/OK | 1 |
| | Fair/Poor | 1 |
| Coverage | Yes | 40 |
| | Partial | 26 |
| | No | 4 |
| Clip matches question | Yes | 67 |
| | No | 3 |
| Reference consistent with clip | Yes | 50 |
| | Doubt | 20 |

Ratings as recorded by the reviewer, before pooling (70 cases). The pooled version is in Table 6.

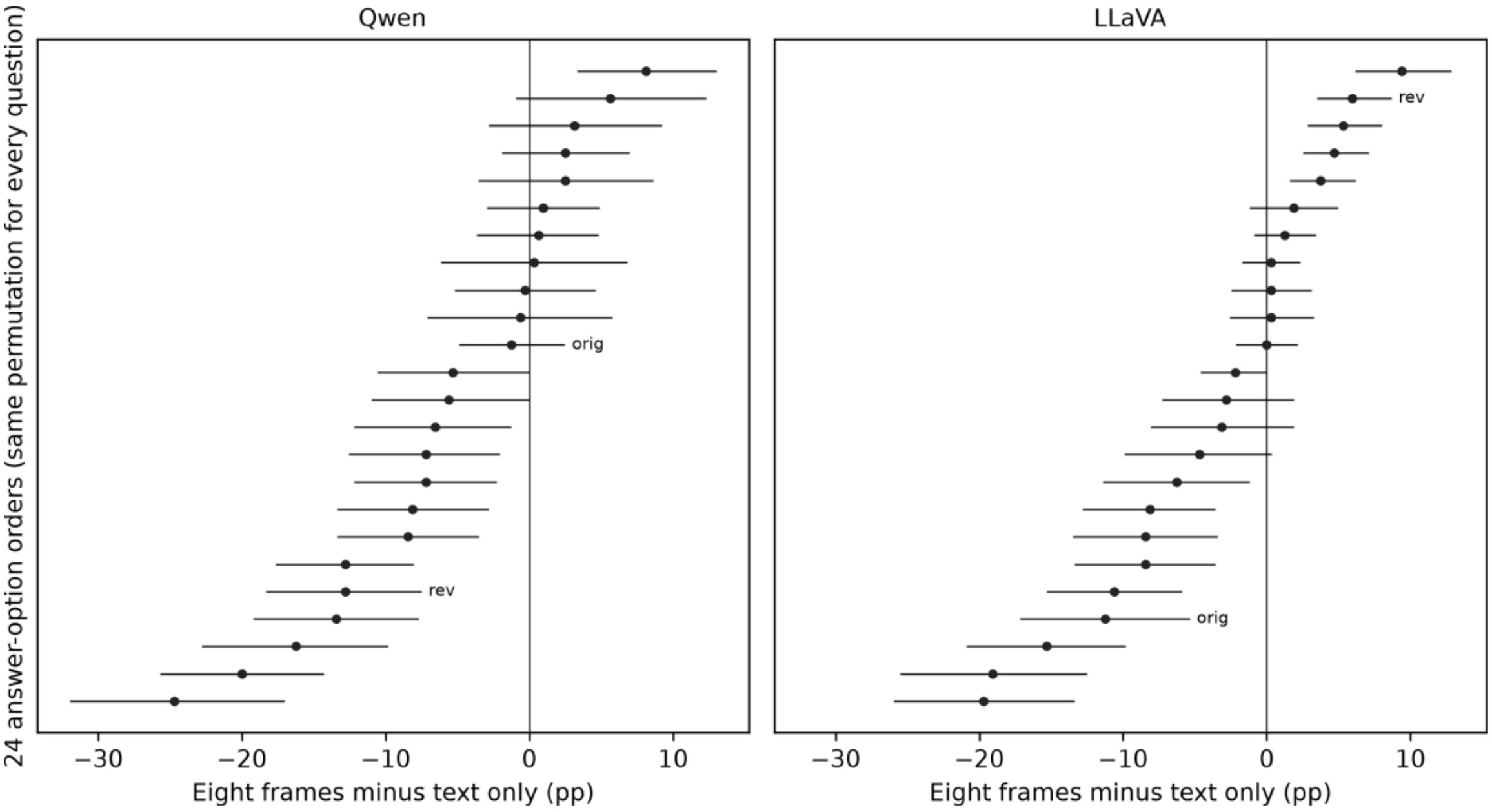

**Supplementary Figure 2.** Difference between eight frames and text only in each of the 24 answer-option orders, four-option questions.

Each point is one permutation of the answer options, applied to every four-option question, and orders are sorted by effect within each model panel; ‘orig’ and ‘rev’ mark the original and reversed orders. Horizontal lines are patient-clustered 95% CIs (percentile bootstrap, 10,000 resamples). Negative values mean lower accuracy with eight frames.